\documentclass[letterpaper]{article} %
\usepackage[ccby]{aaai2027}  %
\usepackage[hyphens]{url}  %
\usepackage{graphicx} %
\def\UrlFont{\rm}  %
\usepackage{natbib}  %
\usepackage{caption} %
\usepackage{algorithm}
\usepackage{algorithmic}

\usepackage{newfloat}
\usepackage{listings}
\DeclareCaptionStyle{ruled}{labelfont=normalfont,labelsep=colon,strut=off} %
\floatstyle{ruled}
\newfloat{listing}{tb}{lst}{}
\floatname{listing}{Listing}

\usepackage{booktabs}
\usepackage{multirow}
\PassOptionsToPackage{table}{xcolor}
\usepackage{amsmath}
\usepackage{color}
\usepackage{xcolor}
\usepackage{subcaption}
\usepackage{amssymb}
\usepackage{pifont}
\usepackage[capitalize]{cleveref}
\usepackage[linesnumbered,ruled,vlined,algo2e]{algorithm2e}
\crefname{section}{Sec.}{Secs.}
\Crefname{section}{Section}{Sections}
\Crefname{table}{Table}{Tables}
\crefname{table}{Tab.}{Tabs.}

\newcommand{\method}{GLARE-Face}

\newcommand{\figref}[1]{Fig.~\ref{#1}}
\newcommand{\secref}[1]{Sec.~\ref{#1}}

\newcommand{\tabref}[1]{Tab.~\ref{#1}}
\newcommand{\algref}[1]{Alg.~\ref{#1}}
\newcommand{\cmark}{\ding{51}}
\newcommand{\xmark}{\ding{55}}

\title{\method: Global-to-Local DINO-Guided Visual Autoregressive\\ Blind Face Restoration}

\author{
    Tingfeng Hu\textsuperscript{\rm 1}\equalcontrib,
    Feixiang He\textsuperscript{\rm 2}\equalcontrib,
    Wenzhe Zhen\textsuperscript{\rm 1},
    Shuiwang Li\textsuperscript{\rm 3},
    Dan Zeng\textsuperscript{\rm 1, \rm 4}\thanks{Corresponding author: zengd8@mail.sysu.edu.cn.}
}

\affiliations{
    \textsuperscript{\rm 1}School of Artificial Intelligence, Sun Yat-sen University, Zhuhai, China\\
    \textsuperscript{\rm 2}School of Electronic Information, Central South University, Changsha, China\\
    \textsuperscript{\rm 3}Guangxi Key Laboratory of Embedded Technology and Intelligent System,\\ Guilin University of Technology, Guilin, China\\
    \textsuperscript{\rm 4}The Technology Innovation Center for Collaborative Applications of\\Natural Resources Data in GBA, MNR, Guangzhou, China\\
    \{hutf5, zhenwzh\}@mail2.sysu.edu.cn, drfxhe@gmail.com,
    lishuiwang0721@163.com, zengd8@mail.sysu.edu.cn
}

\begin{document}

\maketitle

\begin{abstract}

Blind Face Restoration (BFR) is inherently ill-posed, requiring effective auxiliary guidance to recover faithful high-frequency details. Although Visual Autoregressive (VAR) models excel at coarse-to-fine image generation, their potential for BFR remains largely unexplored. Directly adapting VAR to BFR faces two critical issues: (1) prediction errors propagate and accumulate across scales, making restoration prone to collapse under severe degradations; and (2) parallel token prediction within each scale overlooks local spatial dependencies, resulting in structural inconsistencies. To address these issues, we propose \method, a global-to-local DINO-guided VAR framework with a context-aware masked autoregressive refiner at each scale. Specifically, global DINO features guide coarse-to-fine inter-scale generation, while local DINO features provide context-aware initialization for masked tokens, enabling the refiner to better capture intra-scale spatial dependencies and reduce prediction ambiguity. Extensive experiments on synthetic and real-world datasets verify the effectiveness of our method.

\end{abstract}

\begin{links}
    \renewcommand{\UrlFont}{\rmfamily\color{magenta!65!black}}
    \link{Code, Model}{https://github.com/BRL-SYSU/GlareFace}
\end{links}

\section{Introduction}

Blind face restoration (BFR) aims to recover high-quality (HQ) face images from low-quality (LQ) inputs degraded by unknown and complex corruptions. It has a wide range of applications such as legacy photo enhancement, restoring compressed social media images, and improving low-resolution surveillance images. As an inherently ill-posed problem, BFR requires effective generative prior guidance to resolve the ambiguity between an LQ input and its multiple potential HQ counterparts. Recent advances~\citep{yue2024difface,wang2025osdface} have largely shifted toward diffusion-based models, which reformulate BFR as a conditional image generation problem and significantly improve restoration realism and fidelity. Despite their strong performance, the iterative reverse diffusion process remains computationally expensive and time-consuming. 

Visual Autoregressive (VAR) models~\citep{tian2024var} offer a compelling alternative by reformulating generation as a coarse-to-fine next-scale prediction task, demonstrating strong capability in visual synthesis. Nevertheless, directly applying VAR to BFR remains non-trivial due to two critical challenges. (i) Error Accumulation: the "coarse-to-fine" paradigm of VAR is susceptible to error propagation across scales. Such accumulation becomes particularly detrimental in BFR, where the degraded input may provide unreliable cues. (ii) Structural Inconsistency: the parallel prediction of tokens within each scale often overlooks local spatial dependencies.  As a result, the restoration process may even collapse under severely degraded inputs. Recent VAR-based image super-resolution methods~\citep{qu2025varsr,liu2026alignvar} have attempted to address these issues by introducing scale-wise supervision or an extra diffusion refiner. However, these strategies either only partially alleviate train-test mismatch or rely on auxiliary diffusion-based refinement modules to compensate for missing details, thus limiting the intrinsic potential of VAR for BFR.

\begin{figure}[t]
    \centering
    \includegraphics[width=\linewidth]{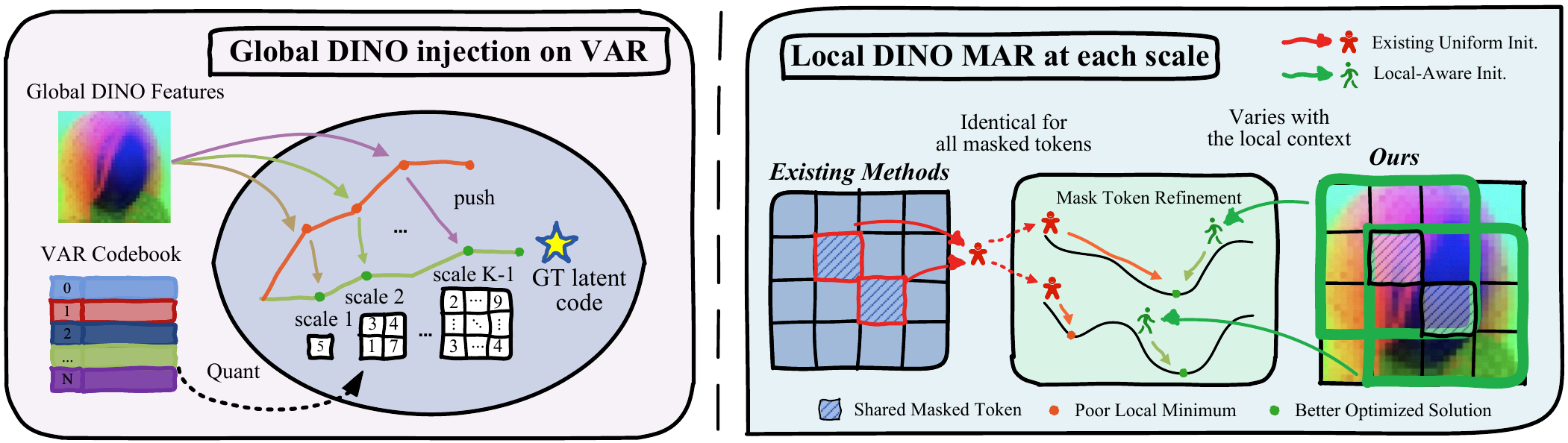}
    \caption{Motivation of \method. 
    }
    \label{fig:teaser}
\end{figure}
Concurrently, leveraging Large Vision-Language Models (e.g., Qwen~\citep{yang2025qwen3}) for textual priors has become a prevalent trend in BFR. However, while textual embeddings provide rich high-level semantics, they are inherently spatial-agnostic, making them suboptimal for preserving pixel-level spatial fidelity. In contrast, 
recent DINO-based vision foundation models~\citep{oriane2025dinov3} provide dense, spatial-aware representations, offering a promising source of guidance for BFR. This paper investigates the untapped potential of DINO priors within the VAR framework. Unlike existing methods that merely integrate DINO features as a global semantic complement, we instead exploit DINO features in a structured global-to-local manner to better address the inherent challenges of adapting VAR for BFR (see Fig.~\ref{fig:teaser}).

Specifically, we propose \textbf{\method}, a \textbf{G}lobal-to-\textbf{L}ocal DINO-guided \textbf{A}uto\textbf{RE}gressive framework for blind \textbf{Face} restoration, equipped with a context-aware masked autoregressive refiner at each scale. As shown in \cref{fig:teaser}, the core idea is to disentangle the role of DINO guidance into two complementary paths. On the one hand, global DINO features are injected into the VAR backbone through cross-attention to guide coarse-to-fine structural generation across scales, thereby improving global consistency and suppressing inter-scale error propagation. On the other hand, local DINO features are leveraged for context-aware masked-token initialization to explicitly model intra-scale spatial dependencies. Instead of using a shared learnable mask token, we initialize masked positions with aligned local DINO semantics, which explicitly reduces prediction ambiguity and provides a more informative starting point for refinement. As a result, the hierarchical alignment and injection of DINO features provide robustness of GLARE-Face against degradation.

During training, the global DINO-guided VAR backbone is first optimized to establish robust coarse-to-fine generation, after which the local DINO-enhanced refiner is introduced for scale-wise refinement. During inference, VAR generation and local DINO-enhanced refinement operate alternately across scales under dual-path DINO guidance for restorations. Our contributions are summarized as follows:
\begin{itemize}
	\item We present a dedicated VAR-based framework, \method, that integrates structured, global-to-local DINO guidance with a scale-wise token prediction refiner, restoring faces with both high fidelity and realism.
	\item  We introduce a local context-aware masked autoregressive refiner, where masked tokens are initialized with aligned local DINO semantics rather than a shared learnable token, reducing prediction ambiguity and improving spatially coherent detail refinement. 
	\item Extensive experiments on both synthetic and real-world datasets demonstrate the effectiveness of \method. Specifically, our global-to-local DINO guidance consistently improves FID across multiple benchmarks. 
    
\end{itemize}

\section{Related Work}
\noindent \textbf{Blind Face Restoration.}
Early methods exploit GAN priors for photorealistic restoration. PULSE~\citep{menon2020pulse} searches the latent space of StyleGAN to match degraded observations, while GFPGAN~\citep{wang2021gfpgan} and GPEN~\citep{yang2021gpen} integrate GAN priors into end-to-end restoration frameworks. However, they often suffer from training instability and may introduce artifacts or distorted identities due to over-reliance on generative hallucination.

Recently, diffusion models have demonstrated strong generative capability and improved stability. DR2~\citep{wang2023dr2} removes degradations before refining details, while DifFace~\citep{yue2024difface} directly projects degraded inputs into intermediate denoising states. However, iterative sampling is computationally expensive and may yield uncertain trajectories. Recent efforts such as OSDFace~\citep{wang2025osdface} and InterLCM~\citep{li2025interlcm} improve efficiency via one-step diffusion or latent consistency models, but still require additional sophisticated identity-aware guidance to preserve identity and structural fidelity.

Inspired by VQ-VAE~\citep{van2017vqvae} and VQGAN~\citep{esser2021vqgan}, VQFR~\citep{gu2022vqfr}, CodeFormer~\citep{zhou2022codeformer}, and RestoreFormer~\citep{wang2022restoreformer} leverage discrete codebooks for faithful and controllable restoration. DAEFR~\citep{tsai2024daefr} further improves code retrieval through association learning. However, their representation capacity is constrained by finite codebook size and quantization errors, limiting the reconstruction of complicated facial structures. Moreover, severe degradations may cause ambiguous code retrieval, resulting in unnatural textures.

\begin{figure*}[t]
    \centering
    \includegraphics[width=0.85\textwidth]{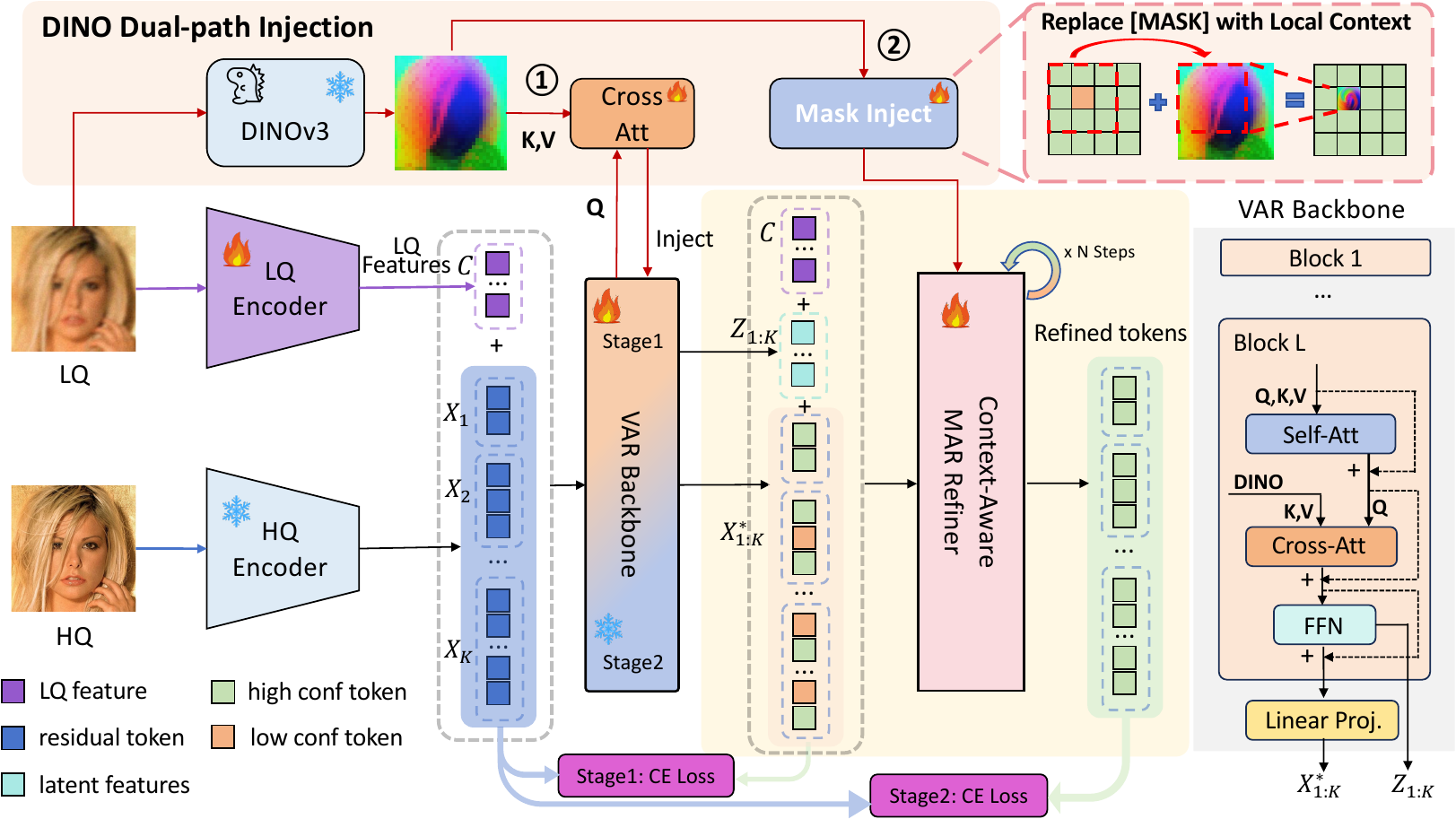}
    \caption{Overview of the \method{} framework. 
    The pipeline consists of a VAR Transformer for coarse-to-fine inter-scale prediction, a Masked AR Transformer for intra-scale refinement, and a DINO Dual-path Injection module. 
    }
    \label{fig:framework}
\end{figure*}

\noindent \textbf{Autoregressive Image Generation.}
Early autoregressive image generation models represent images as raster-ordered sequences of discrete tokens. Parti~\citep{yu2022parti}, LlamaGen~\citep{sun2024llamagen}, and Emu3~\citep{wang2024emu3} scale this paradigm with large language model architectures, while ViT-VQGAN~\citep{yu2022vit-vqgan} and RQ-VAE~\citep{lee2022rqvae} improve tokenization quality. However, raster-order generation incurs high inference cost.
To improve efficiency, MaskGIT~\citep{chang2022maskgit} introduces masked token prediction with parallel decoding via bidirectional Transformers. MUSE~\citep{chang2023muse} and MagVIT~\citep{Yu2023magvit} extend this paradigm to text-to-image and video generation, while MAR~\citep{li2024mar} incorporates diffusion loss to better model token distributions. Despite faster decoding and stronger global context modeling, these methods do not explicitly enforce structured coarse-to-fine generation.

Visual Autoregressive Modeling (VAR)~\citep{tian2024var} reformulates autoregression as coarse-to-fine next-scale prediction. Subsequent works mainly focus on either efficiency or modeling capability. SkipVAR~\citep{li2025skipvar}, HMAR~\citep{kumbong2025hmar} and MVAR~\citep{zhang2026mvar} reduce computation through scale skipping, Markovian scale and spatial conditioning, while VARestorer~\citep{zhu2026varestorer} distills VAR into one-step restoration. Meanwhile, STAR~\citep{ma2024star} and Infinity~\citep{han2025infinity} extend VAR to scalable text-to-image synthesis, whereas VARSR~\citep{qu2025varsr} and AlignVAR~\citep{liu2026alignvar} adapt it to image super-resolution (ISR), demonstrating the effectiveness of structured detail reconstruction. However, AlignVAR relies on Laplacian-derived edge cues that may be unreliable under severe degradation. Despite the highlighted advances, the potential of VAR for BFR remains unexplored.

\section{Preliminaries}
\label{sec:preliminary}
\textbf{Visual Autoregressive Modeling} formulates image generation as a coarse-to-fine next-scale prediction process across spatial scales. An image is quantized into a sequence of multi-scale discrete token maps:
\begin{equation}
    \boldsymbol{X} = (\boldsymbol{X}_1, \boldsymbol{X}_2, \dots, \boldsymbol{X}_K),\, \boldsymbol{X}_k \in [\boldsymbol{V}]^{H_k \times W_k},
\end{equation}
where $\boldsymbol{V}$ is the codebook size and $x_{k}^{(h,w)} \in [\boldsymbol{V}]$ denotes the token at position $(h, w)$ in scale $k$. 

VAR adopts a residual hierarchy, where each scale captures information not explained by lower-resolution representations. The joint distribution is factorized  autoregressively across scales:
\begin{equation}
    p(\boldsymbol{X} \mid \boldsymbol{C}) = \prod_{k=1}^{K} p(\boldsymbol{X}_k \mid \boldsymbol{X}_{<k}, \boldsymbol{C}),
\end{equation}
where $\boldsymbol{X}_{<k}=(\boldsymbol{X}_1, \boldsymbol{X}_2, \dots, \boldsymbol{X}_{k-1})$ and $\boldsymbol{C}$ denotes conditional inputs (e.g., degraded image). Each conditional distribution $p(\boldsymbol{X}_k \mid \boldsymbol{X}_{<k}, \boldsymbol{C})$ is parameterized by a Transformer with $L$ stacked blocks, each of which consists of a multi-head self-attention layer and a feed-forward network. All tokens in $\boldsymbol{X}_{k}$ are predicted in parallel conditioned on $\boldsymbol{X}_{<k}$ and $\boldsymbol{C}$.

\section{Our Method }
\label{sec:method}

\subsection{Overview}
\label{sec:overview}
Our proposed \method{}, a hierarchical restoration framework, as illustrated in \figref{fig:framework}, is built upon two complementary components: (i) \textbf{Global Semantic-Guided Inter-Scale Generation}, which injects high-level semantic priors into the hierarchical coarse-to-fine generation process, enabling reliable semantic propagation across scales to establish globally consistent structures and provide strong guidance for subsequent fine-detail synthesis; (ii) \textbf{Local Context-Aware Intra-Scale Refinement}, which further exploits intra-scale spatial dependencies through a local context-aware mask autoregressive module. Instead of assigning an identical mask token to all masked positions, the proposed refiner initializes each masked token with adaptive local-context features, thereby providing informative spatial priors for subsequent autoregressive refinement. These two mechanisms operate sequentially and alternately: global semantics guide structure formation across scales, while local contexts refine details within each scale.

As shown in \cref{fig:framework}, given a low-quality input image $\boldsymbol{I}_{LQ}$, \method{} reconstructs the high-quality output through $K$ scales. For each scale $k$, the VAR backbone first produces continuous latent features $\boldsymbol{Z}_k$, which encode global and inter-scale semantics. These features are then quantized via a codebook lookup to obtain the discrete token map $\boldsymbol{X}_k$ with spatial resolution $H_k \times W_k$. To further exploit the spatial correlations within the current scale, $\boldsymbol{X}_k$ is processed by the proposed local context-aware Masked AR, which incorporates neighboring contextual information to produce context-enhanced token representations $\boldsymbol{\bar{X}}_k$. The resulting tokens are then propagated to the next scale, enabling progressive coarse-to-fine restoration. After the final scale, the tokens are decoded to obtain the restored image $\boldsymbol{I}_{HQ}$.

\subsection{Global Semantic-Guided Inter-Scale Generation}
\label{sec:gscg}
Although vision foundation models (e.g., DINO) offer strong semantic representations, their integration into VAR-based face restoration remains largely unexplored. Existing VAR-based ISR frameworks primarily rely on hierarchical autoregressive generation without explicitly exploiting visual semantic guidance, making them vulnerable to severe degradations with high structural ambiguity. To address this limitation, we introduce global semantic guidance derived from DINOv3 ~\cite{oriane2025dinov3}, whose robustness and degradation invariance are empirically validated in Sec.~A of Supplementary Material, to guide hierarchical generation.

\paragraph{\textbf{Global Semantic Injection.}} We incorporate global semantic guidance into the VAR backbone through a lightweight cross-attention module. The VAR backbone is shared across all scales and consists of $L$ Transformer blocks, each block comprising a multi-head self-attention layer followed by a feed-forward network (FFN). The cross-attention module is inserted between the self-attention layer and the FFN of every block, yielding the following architecture: 
\(\mathrm{Block} = \mathrm{SelfAttn} \rightarrow \colorbox[RGB]{200,220,220}{\ensuremath{\mathrm{CrossAttn}}} \rightarrow \mathrm{FFN}\).

Formally, for each scale $k$, let $\boldsymbol{\bar{Z}}_k$ denote the latent token features after self-attention, and let $\boldsymbol{F}$ denote the semantic features extracted from DINO. An MLP adapter $\phi_g(\cdot)$ projects $\boldsymbol{F}$ into the latent embedding space, yielding $\tilde{\boldsymbol{F}}_g=\phi_g(\boldsymbol{F})$. Cross-attention is then performed between $\boldsymbol{\bar{Z}}_k$ and $\tilde{\boldsymbol{F}}_g$, and the resulting features are fused with $\boldsymbol{\bar{Z}}_k$ via a residual connection before being fed into the subsequent FFN.

By introducing cross-attention into every Transformer block, global semantic guidance is injected throughout the hierarchical generation process, enabling token representations to continuously interact with high-level semantics while progressively reducing structural ambiguity across scales and promoting globally consistent face restoration.

\begin{figure}[t]
    \centering
    \includegraphics[width=\linewidth]{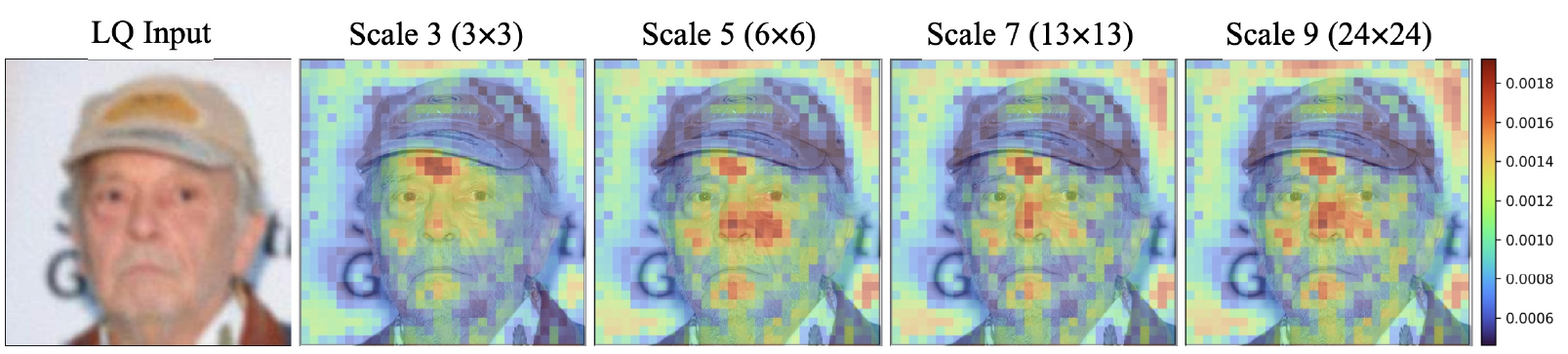}
    \caption{Visualization of cross-attention scores on DINO features across scales. We show attention maps at the 3rd, 5th, 7th, and 9th scales for a query token at the image center.}
    \label{fig:insights_analysis}
\end{figure}

\subsection{Local Context-Aware Intra-Scale Refinement}
\label{sec:lsir}

While global semantic guidance improves structural consistency across scales, the VAR framework still lacks explicit modeling of intra-scale spatial dependencies. As discussed in \cref{sec:preliminary}, tokens in $\boldsymbol{X}_k$ are predicted in parallel, without explicit modeling of spatial correlations among neighboring tokens. This often causes local artifacts such as texture inconsistency and loss of fine-grained details, as shown in \cref{fig:ablation_visual}. In addition, relying solely on global semantic guidance may cause attention to correlate with distant background regions rather than spatially relevant facial structures. To better understand this issue, we visualize attention maps on DINO features across scales. As shown in \cref{fig:insights_analysis}, when the query token is located at the image center, attention covers not only the corresponding facial region but also distant background areas, particularly around boundaries. This observation motivates incorporating local contextual cues to reinforce spatially relevant facial structures during intra-scale refinement.

To address these limitations, we propose a Local Context-Aware Masked Autoregressive Refinement, which performs iterative intra-scale refinement by incorporating position-specific local contextual information. Instead of using a shared mask token, the proposed refinement initializes each masked token with adaptive local-context features derived from its spatial neighborhood, encouraging the model to focus on spatially relevant facial structures while suppressing interference from distant background regions. This context-aware initialization reduces prediction ambiguity and facilitates more reliable autoregressive refinement.

\paragraph{\textbf{Masked Autoregressive Refinement.}}Given the token map $\boldsymbol{X}_k$ at scale $k$, we perform multi-step masked autoregressive refinement. In step $i$, a binary mask $\mathcal{M}_k^{(i)} \subset \{1, \dots, H_k W_k\}$ is constructed to indicate uncertain tokens, while its complement $\bar{\mathcal{M}}_k^{(i)}$ serves as visible context.
The conditional distribution over masked tokens is factorized as 

\begin{equation}
p\!\left(\boldsymbol{X}_k^{\mathcal{M}_k^{(i)}} \mid \boldsymbol{\Omega}_k^{(i)}\right)
=
\prod_{j\in\mathcal{M}_k^{(i)}}
p\!\left(\boldsymbol{x}_{k,j} \mid \boldsymbol{\Omega}_k^{(i)}\right).
\end{equation}

where $\boldsymbol{\Omega}_k^{(i)} = \bigl( \boldsymbol{X}_k^{\bar{\mathcal{M}}_k^{(i)}}, \boldsymbol{Z}_k, \boldsymbol{C} \bigr)$ denotes the conditioning context comprising the visible tokens, continuous features, and conditional input, respectively.

To progressively shift from coarse correction to fine-grained detail recovery, we adopt a cosine masking schedule:
\(\gamma^{(i)} = \gamma^{(0)} \cos\left(\frac{i\pi}{2N}\right),\quad i=0,\ldots,N-1\),
which gradually reduces the masking ratio and focuses refinement on increasingly finer structures.

\paragraph{\textbf{Local Context-Aware Mask Initialization.}}
Conventional masked autoregressive models initialize all masked positions using a shared mask embedding, ignoring the spatial heterogeneity of different facial regions (e.g., eyes, nose, and mouth). To address this limitation, we initialize each masked token with adaptive local-context features extracted from DINO representations. Since DINO features extracted from degraded inputs may contain inaccurate semantics, we use them as initialization to allow MAR to progressively refine the resulting token representations through contextual modeling, thereby avoiding the repeated injection of potentially inaccurate guidance via cross-attention.

Concretely, DINO features are first projected into the latent embedding space through an MLP projector $\phi_l(\cdot)$ and downsampled to the corresponding scale, $\tilde{\boldsymbol{F}}_l=\mathcal{D}_k\left(\phi_l(\boldsymbol{F})\right)$. For each masked position $j \in \mathcal{M}_k^{(i)}$, we extract a local DINO patch $\tilde{\boldsymbol{F}}_l[\mathcal{R}_j]$:
\begin{equation}
e_j = g_\theta\left(\tilde{\boldsymbol{F}}_l[\mathcal{R}_j]\right),
\end{equation}
where $\mathcal{R}_j$ denotes a neighborhood $m \times m$, and $g_\theta$ is implemented using depthwise separable convolutions.

The resulting $e_j$ is used to initialize the masked token $j$: 
\begin{equation}
x_{k,j}^{\text{masked}} = e_j, \quad \forall j \in \mathcal{M}_k^{(i)}.
\end{equation}
while visible tokens $j \in \mathcal{\bar{M}}_k^{(i)}$ remain unchanged. Compared with a shared mask token, this context-aware initialization provides position-specific priors that better preserve local facial structures and reduce prediction ambiguity during autoregressive refinement.

\begin{table*}[t]
  \centering
  \setlength{\tabcolsep}{2pt}
  \renewcommand{\arraystretch}{1.05}
  {\fontsize{9}{11}\selectfont\rmfamily
  \resizebox{\textwidth}{!}{%
  \begin{tabular}{@{}l|cccc|cccc|cccc||cc|cc@{}}
    \hline
    & \multicolumn{12}{c||}{\textbf{Synthetic Benchmark}}
    & \multicolumn{4}{c}{\textbf{Real-world Benchmarks}} \\
    \cline{2-17}

    & \multicolumn{12}{c||}{CelebA-Test}
    & \multicolumn{2}{c|}{LFW-Test}
    & \multicolumn{2}{c}{WIDER-Test} \\

    & \multicolumn{4}{c}{Mild Degradation}
    & \multicolumn{4}{c}{Moderate Degradation}
    & \multicolumn{4}{c||}{Heavy Degradation}
    & \multicolumn{2}{c|}{Mild}
    & \multicolumn{2}{c}{Heavy} \\
    \cline{2-17}

    Methods
    & FID$\downarrow$ & MUSIQ$\uparrow$ & LPIPS$\downarrow$ & LMD$\downarrow$
    & FID$\downarrow$ & MUSIQ$\uparrow$ & LPIPS$\downarrow$ & LMD$\downarrow$
    & FID$\downarrow$ & MUSIQ$\uparrow$ & LPIPS$\downarrow$ & LMD$\downarrow$
    & FID$\downarrow$ & MUSIQ$\uparrow$
    & FID$\downarrow$ & MUSIQ$\uparrow$ \\
    \hline

    Input
    & 116.56 & 20.68 & 0.418 & 9.33
    & 145.23 & 17.00 & 0.442 & 12.08
    & 199.06 & 14.58 & 0.515 & 47.52
    & 137.54 & 26.86
    & 201.31 & 14.22 \\

    $\text{GFPGAN}^{\text{[CVPR'21]}}$
    & 46.77 & 75.29 & \textcolor{blue}{0.290} & \textcolor{blue}{3.96}
    & 46.74 & 75.29 & \textcolor{cyan!60!black}{0.306} & \textcolor{cyan!60!black}{4.16}
    & 48.13 & 75.36 & 0.346 & 5.06
    & 53.87 & 71.30
    & 50.36 & 65.20 \\

    $\text{GPEN}^{\text{[CVPR'21]}}$
    & 45.23 & \textcolor{blue}{75.53} & 0.301 & 4.07
    & 45.09 & \textcolor{red}{75.72} & 0.318 & 4.27
    & 45.09 & 75.46 & 0.360 & 5.45
    & 55.91 & 71.58
    & 57.72 & 65.19 \\
    \hline

    $\text{VQFR}^{\text{[ECCV'22]}}$
    & 46.62 & 74.01 & 0.298 & 4.23
    & 47.32 & 73.84 & \textcolor{blue}{0.304} & 4.34
    & 49.98 & 73.66 & \textcolor{blue}{0.328} & 4.75
    & 50.10 & 74.39
    & 38.14 & 71.41 \\

    $\text{CodeFormer}^{\text{[NeurIPS'22]}}$
    & 52.65 & \textcolor{cyan!60!black}{75.51} & \textcolor{red}{0.281} & 4.00
    & 53.11 & \textcolor{cyan!60!black}{75.55} & \textcolor{red}{0.293} & \textcolor{blue}{4.12}
    & 54.87 & \textcolor{blue}{75.80} & \textcolor{red}{0.325} & \textcolor{blue}{4.73}
    & 51.81 & \textcolor{cyan!60!black}{75.47}
    & 39.23 & 73.40 \\

    $\text{DAEFR}^{\text{[ICLR'24]}}$
    & \textcolor{cyan!60!black}{40.64} & 75.28 & 0.315 & 4.23
    & \textcolor{cyan!60!black}{41.09} & 75.28 & 0.320 & 4.32
    & \textcolor{cyan!60!black}{42.62} & 75.19 & 0.344 & 4.80
    & 47.70 & \textcolor{red}{75.84}
    & \textcolor{blue}{36.81} & 74.15 \\
    \hline

    $\text{DifFace}^{\text{[TPAMI'24]}}$
    & \textcolor{red}{37.34} & 69.33 & 0.335 & 4.31
    & \textcolor{blue}{38.33} & 68.96 & 0.339 & 4.37
    & \textcolor{blue}{42.04} & 67.99 & 0.356 & 4.84
    & \textcolor{cyan!60!black}{46.67} & 69.86
    & 37.70 & 64.89 \\

    $\text{OSDFace}^{\text{[CVPR'25]}}$
    & 44.26 & 75.41 & 0.310 & \textcolor{red}{3.84}
    & 44.18 & 75.46 & 0.311 & \textcolor{red}{3.94}
    & 45.70 & \textcolor{cyan!60!black}{75.65} & \textcolor{cyan!60!black}{0.339} & \textcolor{red}{4.52}
    & \textcolor{red}{44.97} & 75.35
    & \textcolor{red}{34.80} & \textcolor{cyan!60!black}{74.60} \\
    \hline

    $\text{VARSR}^{\text{[ICML'25]}}$
    & 46.10 & 74.82 & 0.305 & 4.04
    & 47.88 & 75.04 & 0.315 & 4.19
    & 52.69 & 75.63 & 0.349 & 4.94
    & 50.10 & 75.18
    & 40.80 & \textcolor{red}{75.35} \\

    \textbf{\method (Ours)}
    & \textcolor{blue}{38.01} & \textcolor{red}{75.70} & \textcolor{cyan!60!black}{0.294} & \textcolor{cyan!60!black}{3.98}
    & \textcolor{red}{38.28} & \textcolor{blue}{75.70} & 0.308 & \textcolor{blue}{4.12}
    & \textcolor{red}{38.73} & \textcolor{red}{75.95} & 0.350 & \textcolor{cyan!60!black}{4.74}
    & \textcolor{blue}{46.61} & \textcolor{blue}{75.70}
    & \textcolor{cyan!60!black}{37.42} & \textcolor{blue}{75.11} \\

    \hline
  \end{tabular}
  }}
  \caption{Quantitative comparison on the CelebA-Test under three
  degradation settings and two real-world datasets. The best, second-best, and third-best results are highlighted in \textcolor{red}{red}, \textcolor{blue}{blue}, and \textcolor{cyan!60!black}{cyan} font.}
  \label{tab:quantitative_comparison}
\end{table*}

\subsection{Training and Inference}
\label{sec:training_inference}
During training, we adopt teacher-forcing to enable efficient parallel optimization across scales, where each scale is conditioned on the ground-truth token maps from preceding scales. During inference, the model proceeds autoregressively, using the predictions from previous scales as inter-scale context. Although this introduces exposure bias, the proposed global semantic guidance and local context-aware refinement implicitly mitigate error accumulation across scales. Related analysis can be seen in Sec. B of the supplement.

\textbf{Training.}
We adopt a two-stage optimization strategy that separately trains the inter-scale generation and intra-scale refinement modules.

\textit{Stage I: VAR Inter-Scale Generation.}
We first train the VAR backbone augmented with DINO-guided cross-attention. At each scale $k$, the ground-truth token maps from preceding scales $(\boldsymbol{X}_1^*, \boldsymbol{X}_2^*, \dots, \boldsymbol{X}_{k-1}^*)$ are used as inter-scale context, and the model predicts the current token map using a cross-entropy loss:
\begin{equation}
    \mathcal{L}_{\text{VAR}} = -\sum_{k=1}^{K} \sum_{j=1}^{|\boldsymbol{X}_k|} \log p_\theta\!\left(\boldsymbol{x}_{k,j} \mid \boldsymbol{X}_1^*, \dots, \boldsymbol{X}_{k-1}^*,\, \boldsymbol{C}\right).
\end{equation}
This stage enables the VAR backbone to learn robust coarse-to-fine structural generation under global semantic guidance, ensuring structural consistency across scales.

\textit{Stage II: Masked AR Intra-Scale Refinement.}
After Stage I, the pretrained VAR backbone is frozen, and the proposed refiner consisting of only three additional Transformer blocks is optimized independently. Specifically, for each scale, we randomly mask a subset of tokens in the ground-truth token map $\boldsymbol{X}^*_k$ and train the refinement module to reconstruct the masked tokens conditioned on the visible tokens $\boldsymbol{X}_k^{*^{\bar{\mathcal{M}}_k}}$, the continuous latent features $\boldsymbol{Z}_k$ produced by the VAR backbone, and the condition $\boldsymbol{C}$.
The training objective is:
\begin{equation}
    \mathcal{L}_{\text{refiner}} = -\sum_{k=1}^{K} \sum_{j \in \mathcal{M}_k} \log p_\eta\!\left(x_{k,j} \mid \boldsymbol{X}_k^{*^{\bar{\mathcal{M}}_k}},\, \mathbf{Z}_k,\, \boldsymbol{C}\right),
\end{equation}
where $\eta$ denotes the parameters of the appended MAR blocks together with the local DINO injection module.  Such a decoupled optimization strategy stabilizes training and encourages the refiner to complement, rather than disturb, the converged global representations.

\textbf{Inference.}
During inference, the VAR backbone and the refiner module operate in an alternating coarse-to-fine manner across scales. At each scale $k$, VAR first predicts an initial token map $\boldsymbol{X}_k$ and then leverages the proposed refiner module to further improve the token prediction. After refinement, the refined tokens are passed to the next scale, and after all scales are processed, the final token maps are decoded by the VQ-VAE decoder to obtain the restored image.

\section{Experiments}

\begin{figure*}[t]
    \centering

    \begin{subfigure}[t]{\textwidth}
        \centering
        \includegraphics[width=\textwidth]{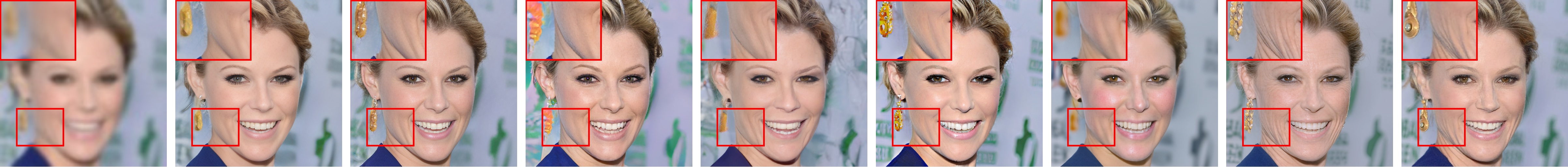}
    \end{subfigure}
    
    \begin{subfigure}[t]{\textwidth}
        \centering
        \includegraphics[width=\textwidth]{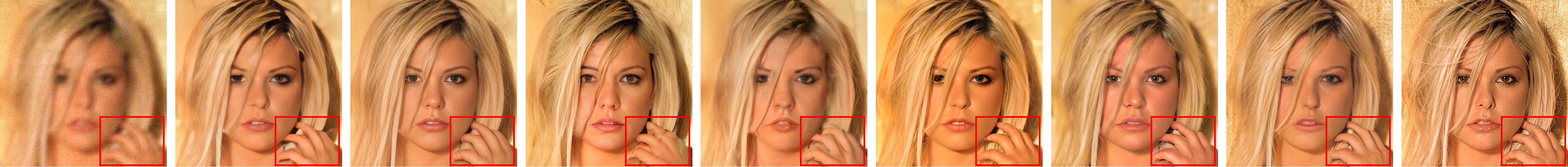}
    \end{subfigure}

    \begin{subfigure}[t]{\textwidth}
        \centering
        \includegraphics[width=\textwidth]{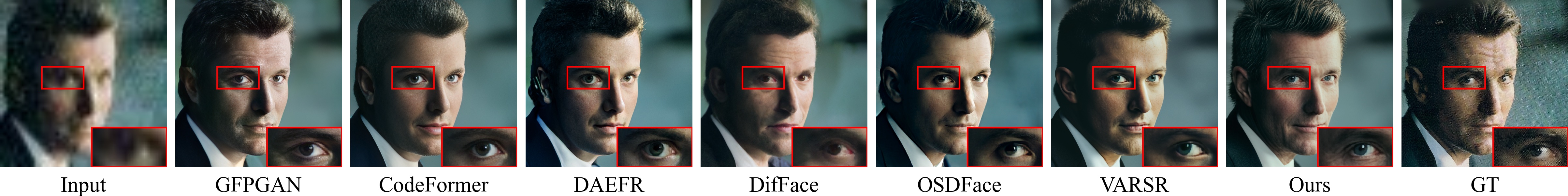}
    \end{subfigure}
    \caption{Visual comparison on the CelebA-Test dataset. Zoom in for details.}
    \label{fig:celeba_three_settings}
\end{figure*}
\subsection{Experimental Settings}
\paragraph{\textbf{Datasets.}}
We train our method on 70,000 high-quality images of FFHQ~\citep{karras2019ffhq}, resized to $512\times512$,
and evaluate it on CelebA-Test~\citep{karras2017celeba}, LFW-Test~\citep{huang2008lfw}, and WIDER-Test~\citep{yang2016wider}. For synthetic evaluation, CelebA-Test inputs are generated using the same degradation pipeline under three severity levels (FID: 116, 145, and 199). For real-world evaluation, LFW-Test contains mild degradations, whereas WIDER-Test presents more severe blur, noise, pose variation, and occlusion. These datasets jointly assess robustness and generalization under diverse blind degradations.

\paragraph{\textbf{Metrics.}}
On the synthetic dataset with available ground truth, we adopt FID~\citep{heusel2017fid}, LPIPS~\citep{zhang2018lpips}, MUSIQ~\citep{ke2021musiq}, LMD. FID measures the distribution similarity. LPIPS assesses perceptual fidelity, while MUSIQ evaluates the no-reference perceptual quality, and LMD measures facial structural fidelity. On real-world datasets, we report FID and MUSIQ. 

\paragraph{\textbf{Baselines.}}
We compare our method against state-of-the-art BFR methods, including GAN-based (GFPGAN, GPEN), codebook-based (VQFR, CodeFormer, DAEFR), and diffusion-based methods (DifFace, OSDFace), following their official implementations. We also adapt VARSR to BFR by fine-tuning its VQ-VAE and training it on FFHQ. Implementation details are provided in the supplement.

\subsection{Main Results}

\paragraph{\textbf{Quantitative results.}}
We conduct quantitative comparisons on CelebA-Test with increasing degradation level (FID of input: 116, 145, and 199) and the real-world LFW-Test and WIDER-Test datasets, as reported in \cref{tab:quantitative_comparison}. Overall, \method\ achieves competitive performance across all synthetic settings and real-world datasets. On CelebA-Test, \method\ attains the best FID in Settings II and III, and the second-best FID in Setting I. For MUSIQ, it ranks first in Settings I and III, and remains competitive in Setting II. These results indicate that our method effectively restores high-quality facial distributions while maintaining strong perceptual quality. As degradation becomes more severe, our approach maintains stable performance and consistently outperforms most existing methods, demonstrating strong robustness to varying degradation levels. Moreover, \method\ remains competitive on LPIPS and LMD, suggesting that it not only enhances visual realism but also preserves facial geometric structure.

On real-world datasets, \method\ shows strong competitiveness on both LFW-Test and WIDER-Test, demonstrating good generalization to real-world degradations. On LFW-Test, it achieves the second-best FID and MUSIQ scores, indicating effective recovery of realistic facial distributions and perceptual quality. On the more challenging WIDER-Test, \method\ remains highly competitive in FID and MUSIQ, suggesting that it produces visually pleasing results without sacrificing distributional fidelity. Overall, these results validate the effectiveness, robustness, and generalization of our DINO-guided global-to-local autoregressive framework for blind face restoration, achieving a favorable balance between structural restoration and perceptual quality under both synthetic and real-world degradations.

\paragraph{\textbf{Qualitative results.}}
The visual comparisons in \figref{fig:celeba_three_settings} demonstrate the effectiveness and robustness of our method under varying degradation levels. \method\ effectively restores fine details in the texture-rich regions such as wrinkles and hair, while preserving coherent facial structures. In contrast, other methods tend to produce over-smoothed skin. Furthermore, our method accurately preserves structural semantics, e.g., hand structures, whereas GAN-based and existing codebook-based approaches often fail to generate plausible hand structures. Even under more severe degradation (FID = 199), our method maintains strong structural consistency and detail fidelity, producing more accurate and natural eyes while effectively avoiding facial structural artifacts. These improvements stem from our DINO-guided coarse-to-fine design, where global guidance ensures more consistent structure and local refinement enhances fine-grained details.

\begin{figure*}[t]
    \centering

    \begin{subfigure}[t]{0.9\textwidth}
        \centering
        \includegraphics[width=\textwidth]{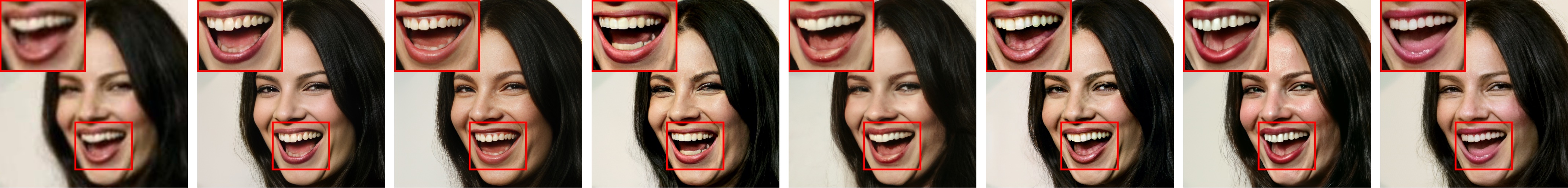}
    \end{subfigure}

    \begin{subfigure}[t]{0.9\textwidth}
        \centering
        \includegraphics[width=\textwidth]{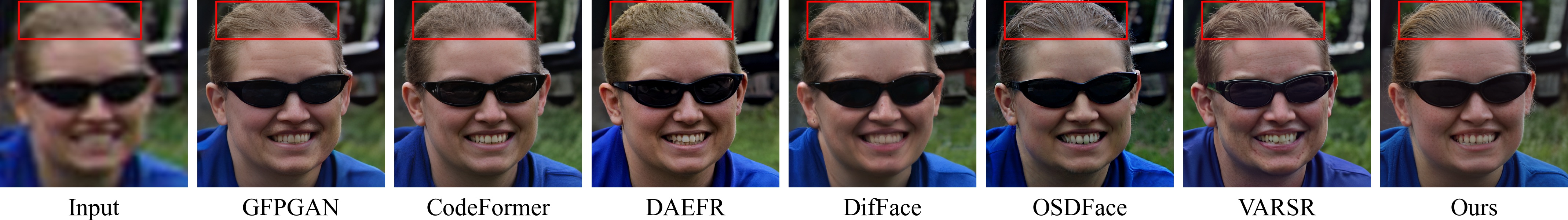}
    \end{subfigure}
    \caption{Qualitative comparison on real-world datasets. The first row is LFW-Test, and the second row is WIDER-Test.}
    \label{fig:realworld_qualitative}
\end{figure*}

We also present qualitative comparisons on real-world degraded images in \figref{fig:realworld_qualitative}, further demonstrating the effectiveness of our method in both structural preservation and texture restoration. Our approach produces natural skin textures, while maintaining plausible facial structure, even in challenging cases such as open-mouth regions involving teeth, tongue, and lips. In contrast, GFPGAN tends to produce over-smoothed skin, while existing methods often introduce unrealistic structural artifacts, particularly in challenging open-mouth regions. \method\ achieves more realistic and coherent restoration with finer details, benefiting from the global-to-local DINO-guided design and the strong generative capacity of the VAR framework. We provide more qualitative comparisons in the supplement.

\subsection{Ablation Study}
\begin{figure*}[t]
    \centering
    \includegraphics[width=0.9\linewidth]
    {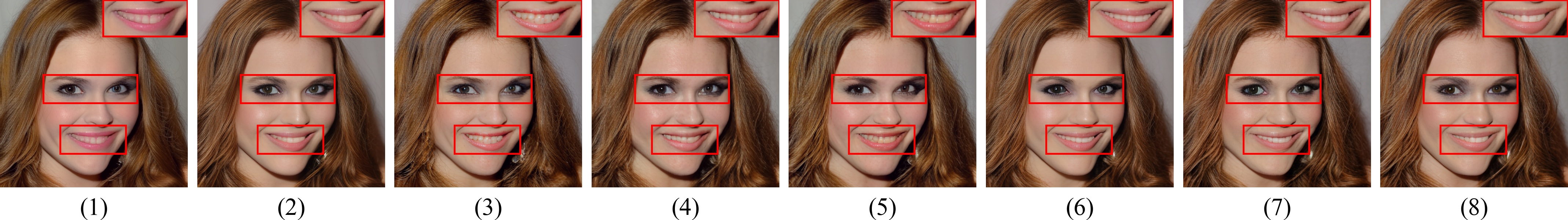}
    \caption{ Qualitative comparison of different ablation settings. Settings (1)--(8) correspond to those in \cref{tab:ablation_glare_bfr}.}
    \label{fig:ablation_visual}
\end{figure*}

We evaluate the effectiveness of each component in \method. For inter-scale generation, we compare the original VAR backbone with its Global DINO-guided variant. For intra-scale refinement, we introduce MAR and compare 3 masked token initialization schemes: shared learnable token, broadcast global DINO features, and spatially aligned local DINO initialization.

\paragraph{\textbf{Quantitative Analysis.}}As shown in \cref{tab:ablation_glare_bfr}, incorporating global DINO guidance into VAR reduces FID from 53.84 to 47.75, while introducing MAR alone further achieves an FID of 41.18 by exploiting intra-scale spatial coherence. Without global guidance, initializing masked tokens with broadcast global DINO features degrades FID from 41.18 to 42.04, potentially due to the introduction of spatially irrelevant semantic cues. \textbf{Interestingly, even spatially aligned local DINO initialization fails to improve FID over the shared learnable token (41.33 vs. 41.18), despite providing position-specific semantic priors. }We hypothesize that local semantic cues alone are insufficient to improve intra-scale refinement. \textbf{This hypothesis is supported by the results obtained with global guidance.} While incorporating global DINO guidance yields no FID improvement with either shared learnable tokens or broadcast global DINO features, it substantially reduces FID from 41.33 to 37.85 and achieves the best MUSIQ of 76.09 when combined with spatially aligned local DINO initialization. These results highlight the complementary roles of our dual-path guidance: global DINO establishes semantic context for inter-scale generation, while local DINO provides spatially aligned cues for intra-scale refinement within this context.

\begin{table}[t]
  \centering
  \setlength{\tabcolsep}{4pt}
  \renewcommand{\arraystretch}{1.12}
  {\fontsize{9}{11}\selectfont\rmfamily
  \resizebox{\columnwidth}{!}{%
  \begin{tabular}{ccclcc}
    \toprule
    \multicolumn{2}{c}{\textbf{Inter-scale Guidance}}
    & \multicolumn{2}{c}{\textbf{Intra-scale Refinement}}
    & \multicolumn{2}{c}{} \\
    \cmidrule(lr){1-2}
    \cmidrule(lr){3-4}
    \textbf{VAR}
    & \textbf{Global DINO}
    & \textbf{MAR}
    & \textbf{Initialization}
    & \textbf{FID}$\downarrow$
    & \textbf{MUSIQ}$\uparrow$ \\
    \midrule

    \cmark & \xmark & \xmark
    & --
    & 53.84 & 75.33 \\

    \cmark & \cmark & \xmark
    & --
    & 47.75 & 75.31 \\

    \midrule

    \cmark & \xmark & \cmark
    & Shared Learnable Token
    & 41.18 & 75.93 \\

    \cmark & \xmark & \cmark
    & Broadcast Global DINO
    & 42.04 & 75.87 \\

    \cmark & \xmark & \cmark
    & Spatially Aligned Local DINO
    & 41.33 & 75.97 \\

    \midrule

    \cmark & \cmark & \cmark
    & Shared Learnable Token
    & 41.41 & 76.08 \\

    \cmark & \cmark & \cmark
    & Broadcast Global DINO
    & 42.59 & 75.70 \\

    \cmark & \cmark & \cmark
    & Spatially Aligned Local DINO
    & \textbf{37.85} & \textbf{76.09} \\

    \bottomrule
  \end{tabular}
  }}
  \caption{Ablation study of \method.}
  \label{tab:ablation_glare_bfr}
\end{table}

\paragraph{\textbf{Qualitative Analysis.}}

As shown in \figref{fig:ablation_visual}, the baseline VAR (1) produces over-smoothed textures and inconsistent eye appearance. Incorporating global DINO guidance (2) improves facial structural coherence but remains limited in recovering fine-grained details. Introducing MAR without global guidance (3--5) enhances local textures, particularly in hair regions, yet inconsistencies in the eyes and teeth persist across different initialization strategies. This suggests that local refinement alone may be constrained by the semantic quality of VAR predictions. With global guidance, shared learnable tokens (6) and broadcast global DINO initialization (7) still exhibit artifacts in local facial structures. In contrast, combining global guidance with spatially aligned local DINO initialization (8) produces more coherent eye structures, natural-looking teeth, and finer textures. Consistent with \cref{tab:ablation_glare_bfr}, these visual results highlight the complementarity of global guidance and spatially aligned local refinement.

\section{Conclusion and Discussion}
We present \method, a blind face restoration framework based on next-scale autoregressive modeling. By introducing masked modeling with adaptive local context-aware refinement, our method exploits intra-scale spatial coherence for consistent token prediction, while global and local semantic priors provide complementary structural guidance and reliable initialization for refinement. Extensive experiments show that our approach achieves competitive, and often superior, fidelity and perceptual quality compared with state-of-the-art methods. 

Although VAR-based restoration is substantially more efficient than diffusion-based approaches (e.g., 4.5$\times$ faster than DifFace), the current framework still relies on full inter-scale conditioning and iterative masked refinement, introducing extra computational overhead. Recent advances such as VARestorer have accelerated next-scale autoregressive generation to a single inference step while maintaining competitive performance. Building on these advances, future work will investigate more efficient inter-scale dependency modeling and distillation strategies to further improve efficiency.

\bigskip
\section*{Acknowledgments}
This work was supported by the National Natural Science Foundation of China (Grant No. 62206123), the Key Science and Technology Program of Lhasa Municipality (Grant No. LSKJ202612), and the Natural Science Foundation of Hunan Province (Grant No. 2026JJ60508).
\bibliography{references.bib}

\appendix
\clearpage
\setcounter{page}{1}
\twocolumn[
    \begin{center}
        {\LARGE\bfseries
        \method: Global-to-Local DINO-Guided Visual
        Autoregressive\\ Blind Face Restoration\par}
        \vspace{0.5em}
        {\Large\bfseries Supplementary Material\par}
    \end{center}
    \vspace{1em}
]

This \textbf{Supplementary Material} provides additional analyses and results to complement the main paper. It is organized into seven parts:

\begin{itemize}
    \item \textbf{Robustness of DINO Semantic Priors (\secref{sec:robust_dino}):} We analyze the robustness and degradation invariance of the DINO semantic features compared with CLIP, ViT, and ResNet features as well as failure cases of our method.

    \item \textbf{Effect of Global DINO Guidance (\secref{sec:acc_w_wo_global_dino}):} We report the token accuracy between VAR-based restoration framework with and without DINO semantic feature guidance, and analyze the effect of Global DINO Guidance.
    
    \item \textbf{Multi-scale Step Schedule for the Local Context-Aware Refiner (\secref{sec:step_schedule}):} We analyze different multi-scale refinement step schedules of the proposed refiner module, and discuss their influence on restoration quality and inference efficiency.
    
    \item \textbf{Efficiency Complexity (\secref{sec:param_time}):} We report the parameter count, FLOPs, and inference time of different methods and ablation variants to provide a clearer comparison of model efficiency.
    
    \item \textbf{More Details of \method{} (\secref{sec:model_details}):} We present implementation details of \method{}, including training details, the VQ-VAE tokenizer, LQ encoder, autoregressive Transformer design, and the training and inference algorithms.

    \item \textbf{Evaluation of identity preservation(\secref{sec:eval_id}):} We evaluate identity preservation across different degradation levels on CelebA-Test and assess downstream face recognition performance on the real-world SCFace benchmark.
    
    \item \textbf{More Visual Comparisons (\secref{sec:more_visual}):} We provide more qualitative comparisons for both ablation settings and state-of-the-art methods on synthetic and real-world datasets, together with additional challenging cases involving large pose variations and occlusions.
    
\end{itemize}

\section{Robustness of DINO Semantic Priors}
\label{sec:robust_dino}
\begin{figure}[t]
    \centering
    \includegraphics[width=0.9\linewidth]{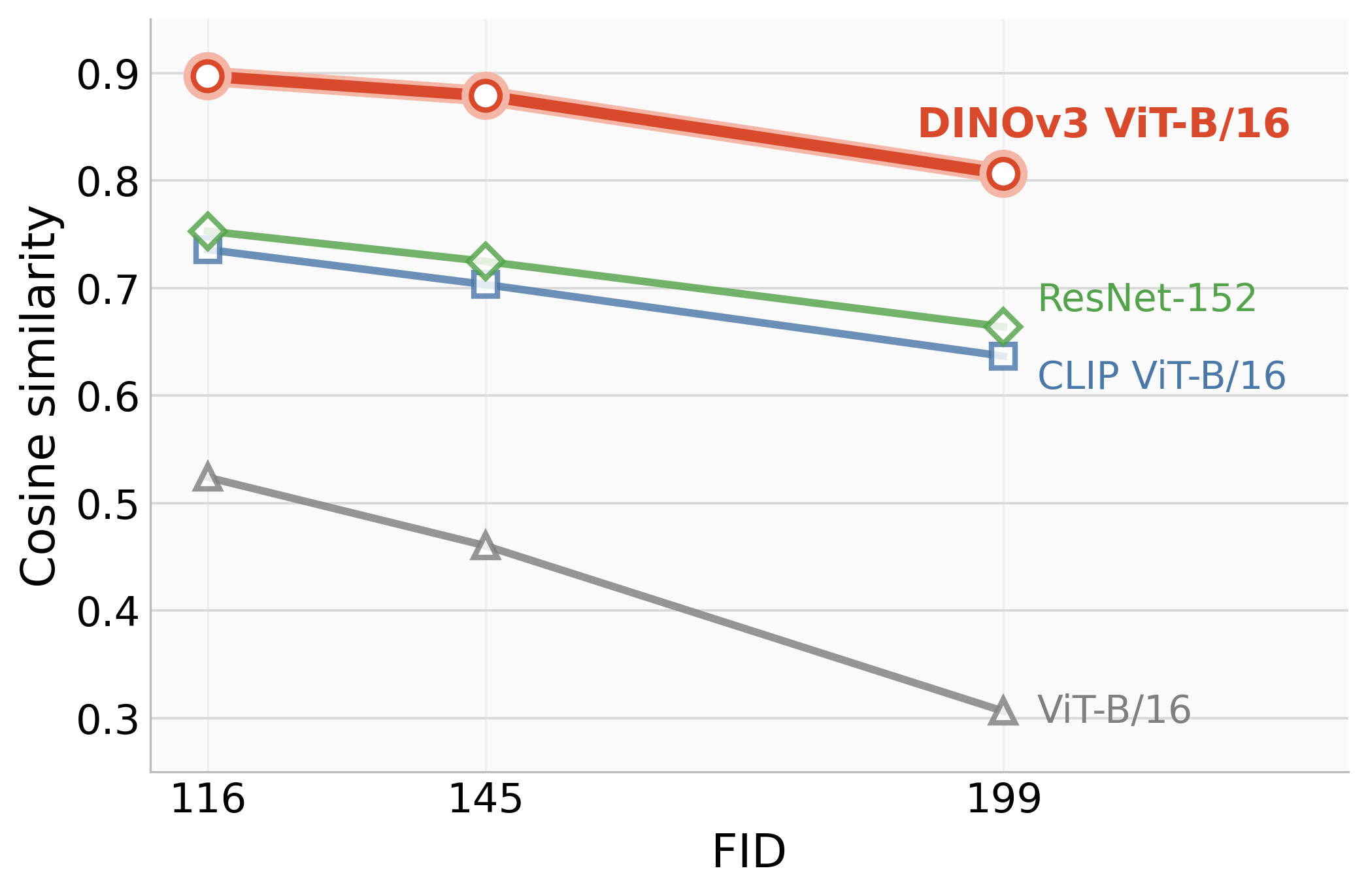}
    \caption{Cosine similarity to GT features under different degradation. DINOv3 maintains the highest degraded-to-GT feature similarity.}
    \label{fig:dino_cos_sim}
\end{figure}

Our Global-to-Local method requires spatially localized dense visual semantic guidance. Via self-supervised learning, DINOv3 offers superior semantic consistency and degradation robustness, serving as a better structural prior for restoration. In contrast, CLIP is more oriented towards global image-text semantic alignment, whereas ResNet and supervised ViTs primarily focus on image-level discriminative features for classification. To further validate this choice, we measure the cosine similarity between dense features extracted from degraded images and their corresponding GT images under different degradation levels. As shown in \cref{fig:dino_cos_sim}, DINOv3 consistently maintains the highest similarity across all degradation levels, demonstrating substantially stronger robustness to degradation and more stable semantic representations than CLIP, ResNet, and ViT features, which is critical for reducing error accumulation and structural inconsistency in VAR-based restoration. We further compare the restoration performance using different encoders for inter-scale guidance in \cref{tab:encoder_ablation}. DINOv3 achieves the lowest FID of 47.75, outperforming ResNet, ViT, and CLIP, confirming that its degradation-robust semantic representations translate into improved restoration quality.

\begin{figure}[t]
    \centering
    \begin{subfigure}[t]{0.4\linewidth}
        \centering
        \includegraphics[width=\linewidth]{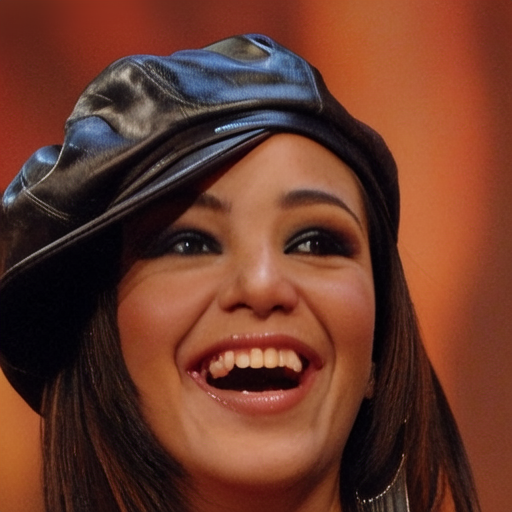}
        \caption{Reconstruction}
    \end{subfigure}
    \hspace{0.06\linewidth}
    \begin{subfigure}[t]{0.4\linewidth}
        \centering
        \includegraphics[width=\linewidth]{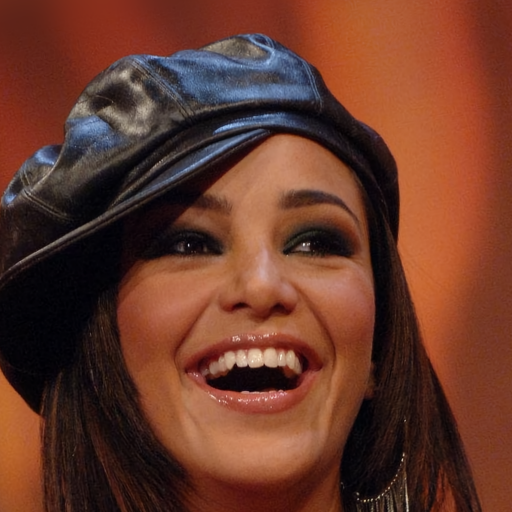}
        \caption{Ground truth}
    \end{subfigure}
    \vspace{-0.3cm}
    \caption{Comparison between the VQ-VAE reconstruction and the ground truth.}
    \vspace{-0.6cm}
    \label{fig:recon_gt}
\end{figure}

Despite the strong degradation robustness of DINO guidance, two practical limitations remain.
\textbf{(1) Reliability of semantic guidance under extreme degradations.}
When the input is severely degraded, substantial semantic and structural information may be heavily lost. In such cases, even DINOv3 may provide less reliable priors, which can occasionally lead to structural or semantic inconsistencies in the restored results, as shown in \cref{fig:failure_cases}.
\textbf{(2) Reconstruction upper bound of the VQ-VAE.}
The restoration quality is also constrained by the reconstruction capacity of the underlying VQ-VAE. Although the adopted VQ-VAE preserves facial appearance well in most cases, quantization and decoding may occasionally introduce deviations in fine-grained regions. For example, \cref{fig:recon_gt} shows a visible discrepancy in the reconstructed teeth compared with the ground truth. Such reconstruction errors may be inherited by the final restored image and therefore impose an upper bound that cannot be fully overcome by more accurate semantic guidance alone.

\begin{table}[t]
    \centering
    \caption{Ablation study on different guidance encoders.}
    \label{tab:encoder_ablation}
    \small
    \setlength{\tabcolsep}{5pt}
    \begin{tabular}{lcccc}
        \toprule
        Encoder & ResNet & ViT & CLIP & DINOv3 \\
        \midrule
        FID$\downarrow$ & 50.02 & 50.46 & 51.51 & \textbf{47.75} \\
        \bottomrule
    \end{tabular}
    \vspace{-0.3cm}
\end{table}

\begin{figure}[t]
    \centering
    \setlength{\tabcolsep}{2pt}
    \begin{tabular}{ccc}
        \includegraphics[width=0.3\linewidth]{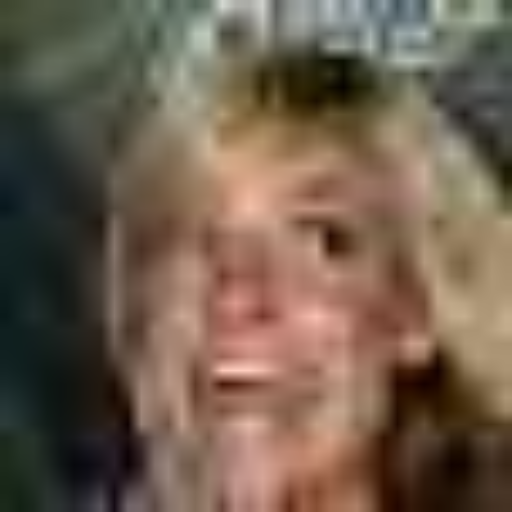} &
        \includegraphics[width=0.3\linewidth]{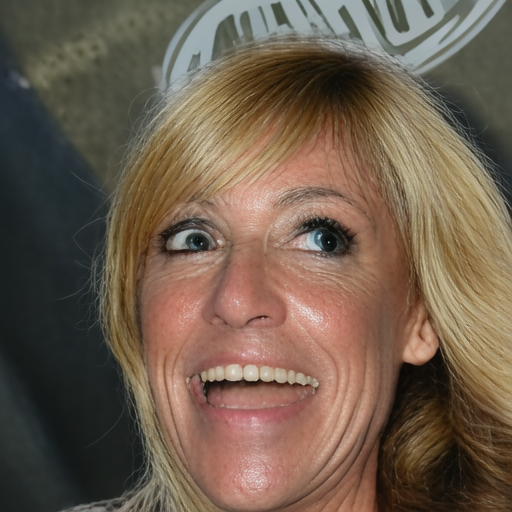} &
        \includegraphics[width=0.3\linewidth]{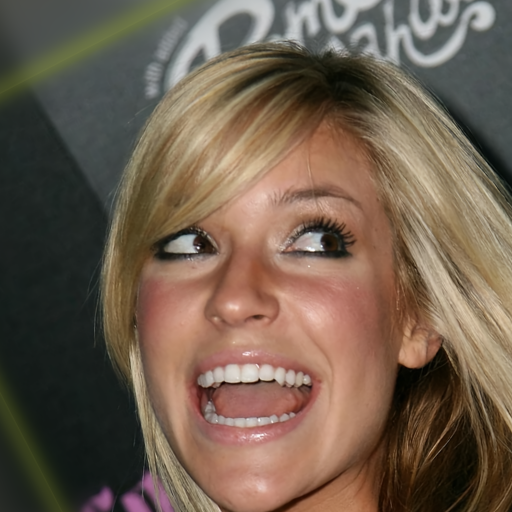} \\
        \includegraphics[width=0.3\linewidth]{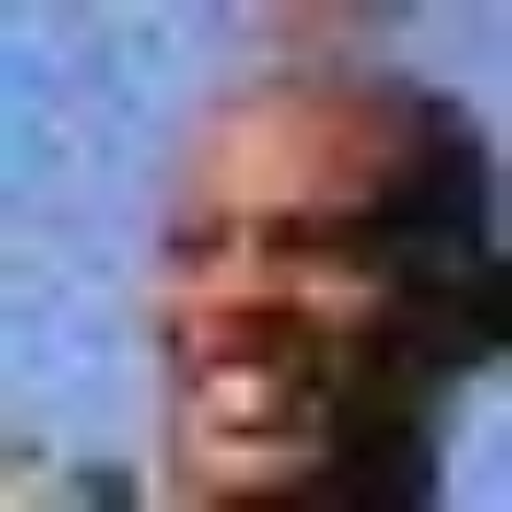} &
        \includegraphics[width=0.3\linewidth]{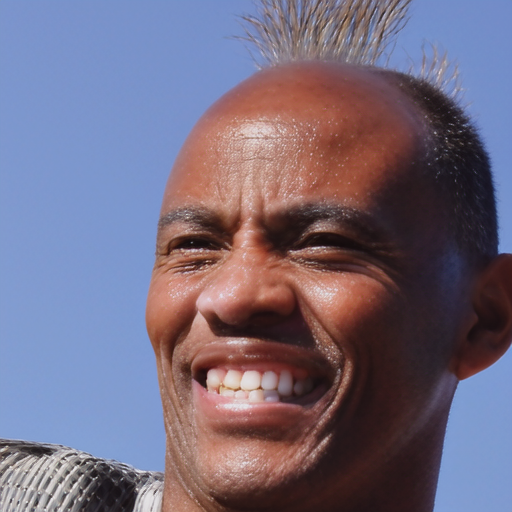} &
        \includegraphics[width=0.3\linewidth]{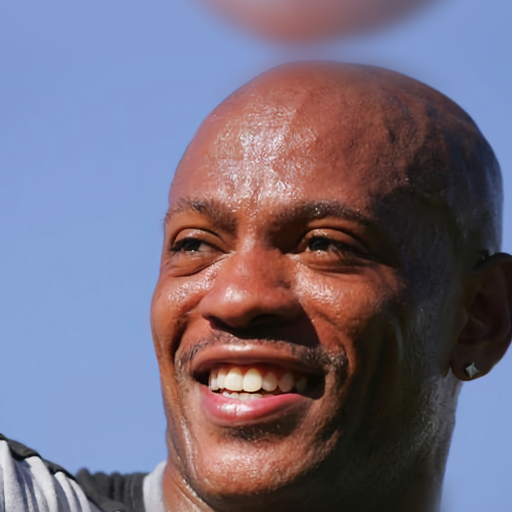} \\
        {\footnotesize LQ} & {\footnotesize Ours} & {\footnotesize GT}
    \end{tabular}
    \vspace{-0.3cm}
    \caption{Failure cases of \method{} under extreme degradations. When the input is severely degraded, the semantic priors extracted by DINO may become less reliable.}
    \label{fig:failure_cases}
\end{figure}

\begin{figure}[t]
    \centering
    \includegraphics[width=\linewidth]{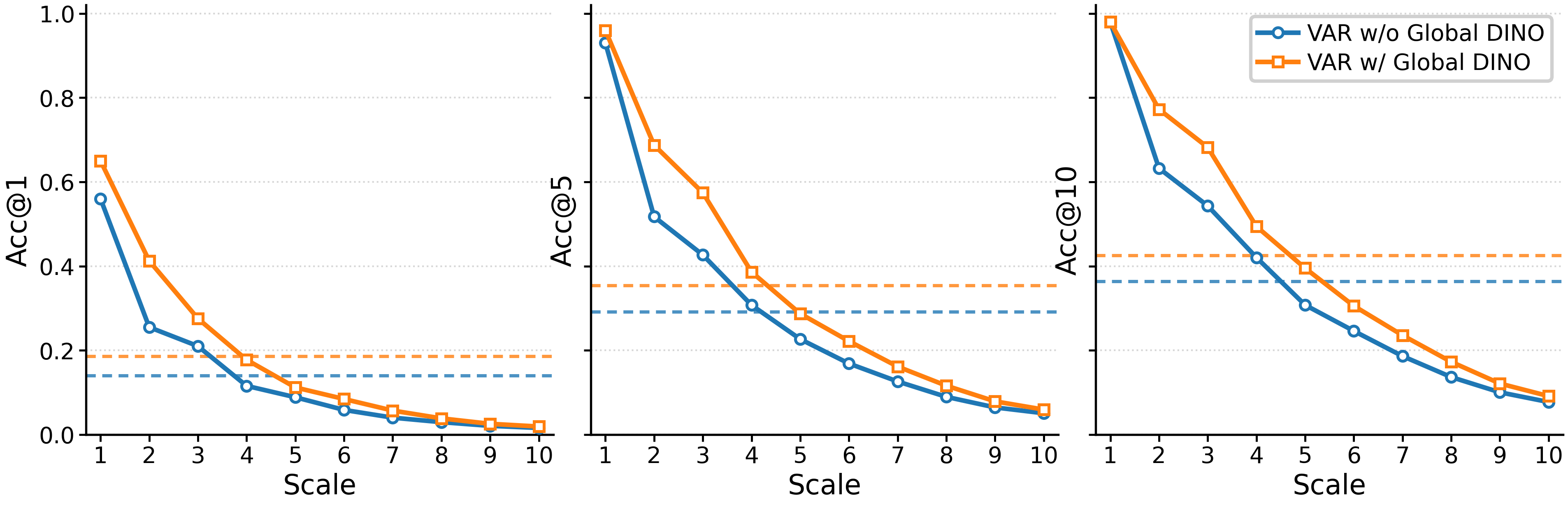}
    \caption{Comparison of token accuracy between VAR with and without Global DINO guidance on 100 degraded FFHQ images. Top-1, top-5 and top-10 token accuracy across 10 scales are reported.}
    \vspace{-0.3cm}
    \label{fig:var_acc}
\end{figure}

\section{Effect of Global DINO Guidance}
\label{sec:acc_w_wo_global_dino}
We report the token accuracy across different scales on 100 degraded images under VAR-based restoration with and without DINO semantic feature guidance, as shown in \cref{fig:var_acc}. At nearly all scales, VAR guided by DINO semantic features achieves higher token accuracy than the setting that relies solely on low-level visual features extracted by an LQ VAE. It demonstrates that DINO can extract well-structured semantic representations from degraded images to provide effective guidance for multi-scale restoration. Consequently, it reduces prediction errors at each scale, mitigates error accumulation during autoregressive inference, and may alleviate the train-test discrepancy to some extent.

\section{Multi-scale Step Schedule for the Local Context-Aware Refiner}
\label{sec:step_schedule}

\begin{table*}[t]
\centering
\caption{Analysis of different refiner step schedules on the CelebA-Test dataset under three degradation settings. 
The three settings correspond to different degradation levels, with input FID values of 116.56 (Mild), 145.23 (Moderate), and 199.06 (Heavy), respectively. 
The first scale contains only one token and therefore does not require iterative refinement, so its step is always set to 0. 
The reported schedules are written in the form of $\{s_1,\dots,s_{10}\}$ over the 10 scales.
The best result is shown in \textbf{bold}, and the second-best result is \underline{underlined}.}
\vspace{-0.3cm}
\label{tab:step_schedule_all}
\small

\begin{minipage}{\textwidth}
\centering
\subcaption*{(a) Mild Degradation}
\begin{tabular}{l l c c c c c c}
\toprule
\textbf{Setting} & \textbf{Step schedule over 10 scales} & \textbf{FID}$\downarrow$ & \textbf{LPIPS}$\downarrow$ & \textbf{MUSIQ}$\uparrow$ & \textbf{LMD}$\downarrow$ & \textbf{Time (ms)}$\downarrow$ \\
\midrule
Constant   & $\{0,4,4,4,4,4,4,4,4,4\}$ & 37.94 & 0.332 & 76.04 & 4.22 & 798.61 \\
Decreasing & $\{0,4,4,4,4,4,0,0,0,0\}$ & 38.53 & \textbf{0.291} & 75.70 & \textbf{3.96} & \underline{691.98} \\
Decreasing & $\{0,4,4,4,2,2,2,0,0,0\}$ & 38.01 & \underline{0.294} & 75.70 & \underline{3.98} & \textbf{676.15} \\
Decreasing & $\{0,8,8,8,4,4,4,2,2,2\}$ & \textbf{36.44} & 0.322 & \underline{76.05} & 4.20 & 797.06 \\
Decreasing & $\{0,8,8,8,4,4,4,0,0,0\}$ & \underline{36.93} & 0.297 & 75.72 & \underline{3.98} & 789.15 \\
Increasing & $\{0,2,2,2,4,4,4,8,8,8\}$ & 37.85 & 0.332 & \textbf{76.09} & 4.27 & 850.12 \\
\bottomrule
\end{tabular}

\vspace{0.6em}

\centering
\subcaption*{(b) Moderate Degradation}
\begin{tabular}{l l c c c c c c}
\toprule
\textbf{Setting} & \textbf{Step schedule over 10 scales} & \textbf{FID}$\downarrow$ & \textbf{LPIPS}$\downarrow$ & \textbf{MUSIQ}$\uparrow$ & \textbf{LMD}$\downarrow$ & \textbf{Time (ms)}$\downarrow$ \\
\midrule
Constant   & $\{0,4,4,4,4,4,4,4,4,4\}$ & 39.68 & 0.343 & 75.97 & 4.37 & 798.61 \\
Decreasing & $\{0,4,4,4,4,4,0,0,0,0\}$ & 38.47 & \textbf{0.304} & 75.61 & \textbf{4.08} & \underline{691.98} \\
Decreasing & $\{0,4,4,4,2,2,2,0,0,0\}$ & 38.28 & \underline{0.308} & 75.70 & 4.12 & \textbf{676.15} \\
Decreasing & $\{0,8,8,8,4,4,4,2,2,2\}$ & \underline{38.16} & 0.334 & \underline{75.98} & 4.26 & 797.06 \\
Decreasing & $\{0,8,8,8,4,4,4,0,0,0\}$ & \textbf{37.07} & 0.311 & 75.71 & \underline{4.09} & 789.15 \\
Increasing & $\{0,2,2,2,4,4,4,8,8,8\}$ & 40.38 & 0.341 & \textbf{76.00} & 4.39 & 850.12 \\
\bottomrule
\end{tabular}

\vspace{0.6em}

\centering
\subcaption*{(c) Heavy Degradation}
\begin{tabular}{l l c c c c c c}
\toprule
\textbf{Setting} & \textbf{Step schedule over 10 scales} & \textbf{FID}$\downarrow$ & \textbf{LPIPS}$\downarrow$ & \textbf{MUSIQ}$\uparrow$ & \textbf{LMD}$\downarrow$ & \textbf{Time (ms)}$\downarrow$ \\
\midrule
Constant   & $\{0,4,4,4,4,4,4,4,4,4\}$ & 43.06 & 0.382 & \textbf{76.43} & 5.00 & 798.61 \\
Decreasing & $\{0,4,4,4,4,4,0,0,0,0\}$ & 40.44 & \textbf{0.343} & 75.85 & \textbf{4.71} & \underline{691.98} \\
Decreasing & $\{0,4,4,4,2,2,2,0,0,0\}$ & \underline{40.00} & \underline{0.346} & 75.92 & \textbf{4.71} & \textbf{676.15} \\
Decreasing & $\{0,8,8,8,4,4,4,2,2,2\}$ & 41.03 & 0.373 & 76.35 & 4.87 & 797.06 \\
Decreasing & $\{0,8,8,8,4,4,4,0,0,0\}$ & \textbf{38.73} & 0.350 & 75.95 & \underline{4.74} & 789.15 \\
Increasing & $\{0,2,2,2,4,4,4,8,8,8\}$ & 42.92 & 0.380 & \underline{76.42} & 5.04 & 850.12 \\
\bottomrule
\end{tabular}
\end{minipage}
\vspace{-0.3cm}
\end{table*}
In \tabref{tab:step_schedule_all}, we further analyze the effect of different refiner step schedules across 10 scales on restoration performance and inference efficiency. Overall, different allocations of refinement steps across scales lead to quality--efficiency trade-offs. 

Specifically, the early scales mainly determine the overall facial structure and coarse-grained semantics, so allocating more steps to these scales generally benefits FID and MUSIQ, indicating that sufficient early refinement helps alleviate structural ambiguity and reduce the accumulation and propagation of global errors. 

The middle scales serve as a critical transition stage from global structure to local facial components, and are particularly important for the consistency of regions such as the eyes, mouth, and hair. For example, $\{0,4,4,4,4,4,0,0,0,0\}$ performs better on distortion-related metrics such as LPIPS and LMD, while moderately reducing the middle-scale steps to $\{0,4,4,4,2,2,2,0,0,0\}$ leads to slightly lower distortion-oriented metrics but achieves a more balanced performance in terms of FID, MUSIQ, and inference efficiency. 

In contrast, the late scales mainly correspond to fine-detail polishing at high resolutions, where allocating too many steps usually brings limited gains while significantly increasing the time cost. For example, the increasing schedule $\{0,2,2,2,4,4,4,8,8,8\}$ does not show clear advantages. We also observe that using more steps in the late scales makes the restored results more prone to grid-like artifacts, possibly because repeated local masked re-prediction in the high-resolution token space amplifies the discrete boundaries and local discontinuities between neighboring tokens. 

Overall, decreasing multi-scale schedules are more consistent with the 
generation characteristics of our framework. We adopt 
$\{0,4,4,4,2,2,2,0,0,0\}$ for mild and moderate degradation settings, 
as it provides a favorable balance between restoration quality and 
computational efficiency. For heavy degradations, we adopt 
$\{0,8,8,8,4,4,4,0,0,0\}$ to allow more extensive refinement at early 
and intermediate scales, improving FID from 40.00 to 38.73. These results also demonstrate the flexibility of our multi-scale 
refinement process, allowing the step allocation across scales to be 
adjusted according to degradation severity and practical requirements.

\section{Efficiency Complexity}
\label{sec:param_time}

\begin{table*}[t]
  \caption{Comparison of module efficiency in terms of additional trainable parameter count, FLOPs, and inference time. For methods involving refiner, the default step schedule is $\{0,4,4,4,2,2,2,0,0,0\}$. The VAR backbone contains 1,065.3M trainable parameters, while the remaining entries report the additional trainable parameters introduced by each configuration.}
  \label{tab:ablation_efficiency}
  \centering
  \small
  \setlength{\tabcolsep}{4pt}
  \renewcommand{\arraystretch}{1.12}
  \begin{tabular}{ccclccc}
    \toprule
    \multicolumn{2}{c}{\textbf{Inter-scale Guidance}}
    & \multicolumn{2}{c}{\textbf{Intra-scale Refinement}}
    & \multicolumn{3}{c}{} \\
    \cmidrule(lr){1-2}
    \cmidrule(lr){3-4}

    \textbf{VAR}
    & \textbf{Global DINO}
    & \textbf{MAR}
    & \textbf{Initialization}
    & \textbf{\shortstack{$\Delta$ Trainable \\ Params (M)}}$\downarrow$
    & \textbf{FLOPs (T)}$\downarrow$
    & \textbf{Time (ms)}$\downarrow$ \\
    \midrule

    \cmark
    & \xmark
    & \xmark
    & --
    & 1065.3 & 12.42 & 337.5 \\

    \cmark
    & \cmark
    & \xmark
    & --
    & 228.1 & 19.17 & 596.4 \\

    \cmark
    & \xmark
    & \cmark
    & \shortstack[l]{Shared Learnable Token}
    & 143.2 & 17.28 & 426.2 \\

    \cmark
    & \cmark
    & \cmark
    & \shortstack[l]{Shared Learnable Token}
    & 371.3 & 25.45 & 710.6 \\

    \cmark
    & \cmark
    & \cmark
    & \shortstack[l]{Broadcast Global DINO}
    & 373.0 & 21.66 & 638.8 \\

    \cmark
    & \cmark
    & \cmark
    & \shortstack[l]{Spatially Aligned Local DINO}
    & 585.2 & 24.23 & 676.2 \\

    \bottomrule
  \end{tabular}
\end{table*}

\tabref{tab:ablation_efficiency} presents the efficiency comparison of different modules. All results are measured on a single RTX 4090 GPU using a single 512×512 input image. We report the additional number of parameters, the floating point operations (FLOPs) for single-image inference, and the corresponding inference time. 

Our method is built upon a VAR backbone with 1,065.3M parameters, as shown in \cref{tab:ablation_efficiency}. Within our ablation settings, the computational cost generally increases as Global DINO and MAR are progressively introduced. The additional MAR module is particularly effective, delivering the largest individual improvement by reducing FID from 53.84 to 41.18 with moderate computational overhead with only 13.4\% of VAR. Spatially aligned local DINO initialization further improves FID significantly from 41.41 to 37.85, despite its additional inference time. Overall, the full model reduces FID by 29.7\% over VAR and achieves the best performance in Tab.2 of the main paper, indicating the effectiveness of our proposed modules, and demonstrating a more favorable efficiency-performance trade-off.

\begin{algorithm2e}[t]
\caption{Two-Stage Training of \method{}}
\label{alg:training}
\footnotesize
\SetKwInput{Input}{Inputs}
\SetKwInput{Hyper}{Hyperparameters}
\Input{LQ image $\boldsymbol{I}_{LQ}$, HQ image $\boldsymbol{I}_{HQ}$}
\Hyper{number of scales $K$, VAR attention mask $M_{\mathrm{VAR}}$, local context-aware MAR (rMAR) attention mask $M_{\mathrm{rMAR}}$}
$\boldsymbol{F} \leftarrow \mathrm{DINO}(\boldsymbol{I}_{LQ})$, $\boldsymbol{C} \leftarrow \mathrm{Enc}(\boldsymbol{I}_{LQ})$\;
$(\boldsymbol{X}_1^*,\ldots,\boldsymbol{X}_K^*) \leftarrow \mathrm{VQ\mbox{-}VAE}(\boldsymbol{I}_{HQ})$\;
$\boldsymbol{X}_{\mathrm{in}} \leftarrow [\mathrm{SOS}, \boldsymbol{X}_1^*, \ldots, \boldsymbol{X}_{K-1}^*]$\;
$\boldsymbol{Y} \leftarrow [\boldsymbol{X}_1^*, \ldots, \boldsymbol{X}_K^*]$\;
\While{Stage I not converged}{
    $\mathrm{Logits}_{\mathrm{VAR}}, \{\boldsymbol{Z}_k\}_{k=1}^K \leftarrow \mathrm{VAR}(\boldsymbol{X}_{\mathrm{in}}, \boldsymbol{C}, \boldsymbol{F}, M_{\mathrm{VAR}})$\;
    $\mathcal{L}_{\mathrm{VAR}} \leftarrow \mathrm{CE}(\mathrm{Logits}_{\mathrm{VAR}}, \boldsymbol{Y})$\;
    update $\theta_{\mathrm{VAR}}$\;
}
freeze $\theta_{\mathrm{VAR}}$\;
\While{Stage II not converged}{
    $\{\boldsymbol{Z}_k\}_{k=1}^K \leftarrow \mathrm{VAR}(\boldsymbol{X}_{\mathrm{in}}, \boldsymbol{C}, \boldsymbol{F}, M_{\mathrm{VAR}})$\;
    sample masks $\{\mathcal{M}_k\}_{k=1}^K$ on $\{\boldsymbol{X}_k^*\}_{k=1}^K$\;
    \For{$k=1,\ldots,K$}{
        $\tilde{\boldsymbol{X}}_k^* \leftarrow \boldsymbol{X}_k^*$\;
        $\boldsymbol{F}_k \leftarrow \mathrm{Downsample}(\boldsymbol{F}, H_k, W_k)$\;
        $e_{k,j} \leftarrow g_{\theta}\!\left(\boldsymbol{F}_k[\mathcal{R}_j]\right), \ \forall j \in \mathcal{M}_k$\;
        $\tilde{\boldsymbol{x}}_{k,j}^* \leftarrow e_{k,j}, \ \forall j \in \mathcal{M}_k$\;
    }
    $\mathrm{Logits}_{\mathrm{rMAR}} \leftarrow \mathrm{rMAR}(\{\tilde{\boldsymbol{X}}^*_k\}_{k=1}^K, \{\boldsymbol{Z}_k\}_{k=1}^K, \boldsymbol{C}, M_{\mathrm{rMAR}})$\;
    $\mathcal{L}_{\mathrm{rMAR}} \leftarrow \sum_{k=1}^{K}\mathrm{CE}(\mathrm{Logits}_{\mathrm{rMAR}}, \boldsymbol{X}_k^*; \mathcal{M}_k)$\;
    update $\theta_{\mathrm{rMAR}}$\;
}
\end{algorithm2e}

\section{More Details of \method{}}
\label{sec:model_details}

\paragraph{\textbf{Training Details.}}
We train the model with AdamW~\citep{loshchilov2017adamw} ($\text{lr}=5\times10^{-5}$) on 4 NVIDIA RTX 4090 GPUs with a total batch size of 48. During inference, we adopt scale-dependent refinement schedules. On CelebA-Test, we adopt a refinement step schedule of $\{0,4,4,4,2,2,2,0,0,0\}$ for mild and moderate degradations and $\{0,8,8,8,4,4,4,0,0,0\}$ for heavy degradations. For real-world datasets, we use $\{0,0,0,0,4,4,4,0,0,0\}$. Following the two-stage training strategy in \algref{alg:training}, the first and second stages are trained for 10 and 20 epochs, respectively.

For each high-quality image \(I_{HQ}\) in FFHQ, we synthesize a corresponding low-quality input \(I_{LQ}\)  using a degradation pipeline: $I_{LQ}=\left\{\left[\left(I_{HQ}\otimes k_{\sigma}\right)\downarrow_{r}+n_{\delta}\right]\mathrm{JPEG}_{q}\right\}\uparrow_{r}$, where \(k_{\sigma}\) denotes a blur kernel (size 41) sampled from isotropic or anisotropic distributions with $\sigma \in [0.1, 15]$, $\downarrow_r$ and $\uparrow_r$ represent downsampling and upsampling with scale factor $r \in [1, 30]$, $n_{\delta}$ denotes additive noise in $[0, 20]$, and \(\mathrm{JPEG}_{q}\) denotes JPEG compression with quality $q \in [30, 95]$. This degradation pipeline covers diverse corruption levels.

\paragraph{\textbf{VQ-VAE Tokenizer}}
We adopt the VQ-VAE architecture from VAR~\citep{tian2024var} as the discrete tokenizer with a multi-scale residual token pyramid 
of $[1,2,3,4,6,9,13,18,24,32]$, of which the codebook size is 4096 and embedding dimension is 1536, along with the class-conditioned image generation (C2I) pretrained weights of VAR backbone from VARSR~\citep{qu2025varsr}, while removing the original diffusion refiner. Since VARSR is pretrained on large-scale real-world images, its tokenizer and backbone provide rich semantic and structural priors. The VAE encoder adopts a downsampling factor of $16$, mapping a $512\times512\times3$ image to a $32\times32\times32$ latent space. To better adapt them to blind face restoration, we further fine-tune the VQ-VAE on FFHQ for 20k iterations using AdamW with a learning rate of $1\times10^{-7}$ and a weight decay of $5\times10^{-2}$, so that it can reconstruct facial structures and fine-grained details more faithfully.

\paragraph{\textbf{LQ Encoder}}
For low-quality image feature extraction, we use a four-layer pyramid CNN encoder with a total downsampling factor of $16\times$, mapping a $512\times512\times3$ input to $32\times32\times32$ low-level appearance features. We also employ a frozen DINOv3~\citep{oriane2025dinov3} ViT-L/16 encoder pretrained on LVD-1689M~\citep{oriane2025dinov3} to extract high-level semantic features of size $32\times32\times1024$. The CNN features are concatenated as a prefix to control autoregressive generation, while the DINO features are injected into the VAR backbone via cross-attention and further locally aggregated to initialize masked features in refiner as semantic guidance.

\paragraph{\textbf{Autoregressive Transformer}}
For the VAR Transformer backbone, we fine-tune all 24 Transformer blocks while jointly training the LQ image encoder in the first training stage. After completing this stage, we introduce three additional Transformer blocks with the same architecture for mask re-prediction. In the second stage, we freeze the VAR Transformer backbone and use the output features from the last VAR block together with the concatenated features from the LQ image encoder as the input to the refiner module. Meanwhile, the DINO features are downsampled to the corresponding scale resolution and processed by a $3\times3$ CNN for local aggregation. The aggregated DINO features are then used to replace the masked embeddings at the corresponding positions, after which the Transformer predicts the tokens at the masked locations.

\begin{figure*}[t]
    \centering
    \includegraphics[width=0.8\linewidth]{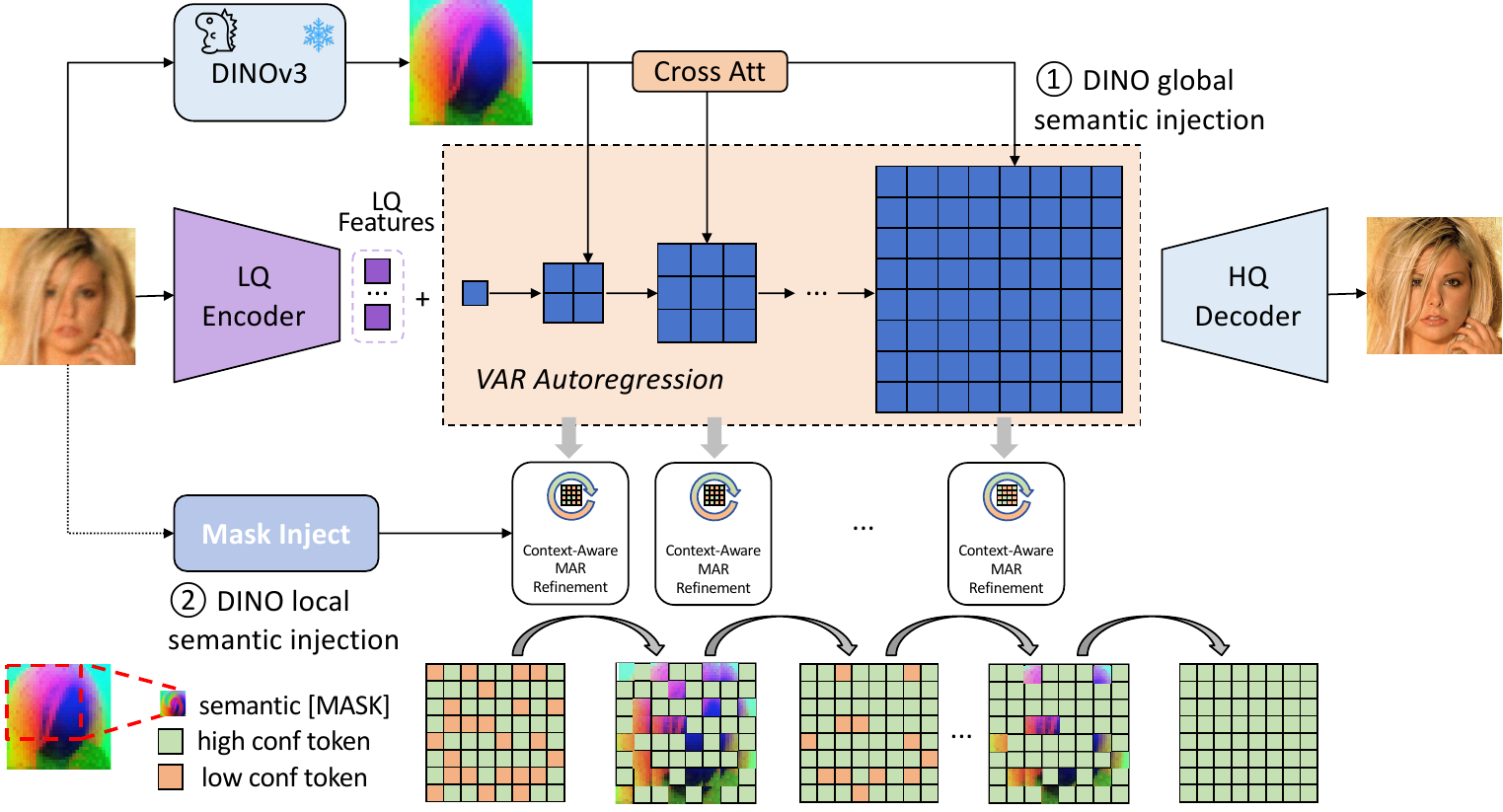}
    \vspace{-0.2cm}
    \caption{Inference pipeline of \method{}. The VAR and MAR 
    modules alternate at each scale: VAR first generates a coarse 
    token map, then MAR iteratively refines it through $N$ 
    mask-and-predict steps before proceeding to the next scale.}
    \vspace{-0.3cm}
    \label{fig:inference}
\end{figure*}

\paragraph{\textbf{Algorithm of \method{}}}
As shown in \algref{alg:training}, both training stages adopt a teacher-forcing strategy. Specifically, the pretrained VQ-VAE decomposes the ground-truth image into multi-scale discrete tokens, which are then used as inputs for the subsequent scale to enable parallelized training. In the second stage, the frozen VAR takes these GT-derived inputs to predict the features of the next scale, which are then further used as inputs to the refiner. During inference, as summarized in \algref{alg:inference} and illustrated in \cref{fig:inference}, we start from the LQ image features together with a learnable $1\times1$ token, and use the VAR backbone to predict the token map of the next scale progressively. Within each scale, we follow MaskGIT to adopt a cosine masking schedule, measuring token confidence by the maximum softmax probability. As VAR provides an initial prediction for all tokens, we skip the first stage of the masking schedule to preserve reliable contextual information. For instance, given two prediction steps (including VAR), we retain the 50\% most confident VAR-predicted tokens and mask the remaining ones for MAR refinement. At each subsequent MAR step, predictions are restricted to masked positions, while previously finalized tokens remain unchanged throughout the refinement process. In addition, DINO features are injected in both global and local manners to provide semantic guidance, thereby alleviating error accumulation and reducing prediction ambiguity.

\begin{algorithm2e}[t]
\caption{Inference of \method{}}
\label{alg:inference}
\footnotesize
\SetKwInput{Input}{Inputs}
\SetKwInput{Hyper}{Hyperparameters}
\Input{LQ image $\boldsymbol{I}_{LQ}$}
\Hyper{number of scales $K$, refinement steps $\{N_k\}_{k=1}^K$}
$\boldsymbol{F} \leftarrow \mathrm{DINO}(\boldsymbol{I}_{LQ})$, $\boldsymbol{C} \leftarrow \mathrm{Enc}(\boldsymbol{I}_{LQ})$\;
$\boldsymbol{\hat{X}}_0 \leftarrow \mathrm{SOS}$\;
\For{$k=1,\ldots,K$}{
    $\mathrm{Logits}_{\mathrm{VAR}}, \boldsymbol{Z}_k \leftarrow \mathrm{VAR}(\boldsymbol{\hat{X}}_{<k}, \boldsymbol{C}, \boldsymbol{F})$\;
    $\boldsymbol{\hat{X}}_k \leftarrow \arg\max (\mathrm{Logits}_{\mathrm{VAR}})$\;
    $\boldsymbol{F}_k \leftarrow \mathrm{Downsample}(\boldsymbol{F}, H_k, W_k)$\;
    \For{$i=1,\ldots,N_k$}{
        $\mathcal{M}_k^{(i)} \leftarrow \mathrm{MaskSchedule}(\boldsymbol{\hat{X}}_k, i)$\;
        $e_{k,j}^{(i)} \leftarrow g_{\theta}\!\left(\boldsymbol{F}_k[\mathcal{R}_j]\right), \ \forall j \in \mathcal{M}_k^{(i)}$\;
        $\tilde{\boldsymbol{X}}_k \leftarrow \boldsymbol{\hat{X}}_k, \quad \tilde{\boldsymbol{x}}_{k,j} \leftarrow e_{k,j}^{(i)}, \ \forall j \in \mathcal{M}_k^{(i)}$\;
        $\boldsymbol{\hat{X}}_k \leftarrow \mathrm{rMAR}(\tilde{\boldsymbol{X}}_k, \boldsymbol{Z}_k, \boldsymbol{C})$\;
    }
}
$\boldsymbol{I}_{HQ} \leftarrow \mathrm{VQ\mbox{-}VAE\ Decoder}(\boldsymbol{\hat{X}}_K)$\;
\Return{$\boldsymbol{I}_{HQ}$}\;
\end{algorithm2e}

\section{Evaluation of identity preservation}
\label{sec:eval_id}

\begin{table}[t]
    \centering
    \caption{Identity preservation comparison using different face recognition models. 
    The best and second-best results are marked in bold and underline, respectively.}
    \label{tab:identity_preservation}
    \setlength{\tabcolsep}{5.5pt}
    \begin{tabular}{lccc}
        \toprule
        Method & ArcFace$\downarrow$ & AdaFace$\downarrow$ & CurricularFace$\downarrow$ \\
        \midrule
        GFPGAN     & 67.4 & 65.0 & 67.4 \\
        GPEN       & 66.6 & 64.0 & 66.3 \\
        VQFR       & 67.9 & 65.8 & 68.0 \\
        CodeFormer & 66.4 & 64.1 & 66.4 \\
        DAEFR      & 69.9 & 67.8 & 70.0 \\
        DifFace    & 70.7 & 68.8 & 70.6 \\
        OSDFace    & \textbf{61.1} & \textbf{58.6} & \textbf{60.8} \\
        VARSR      & 68.3 & 66.2 & 68.1 \\
        \midrule
        \textbf{Ours} 
                   & \underline{66.1} 
                   & \underline{63.8} 
                   & \underline{66.1} \\
        \bottomrule
    \end{tabular}
\end{table}

\paragraph{\textbf{Identity Preservation}.} To further evaluate identity fidelity under severe degradations, we conduct experiments under the heavy degradation setting using three face recognition models, namely ArcFace~\cite{deng2019arcface}, AdaFace~\cite{kim2022adaface}, and CurricularFace~\cite{huang2020curricularface}, all with the IR101 backbone. We measure the angular distance (Deg$\downarrow$) between the embeddings of restored and ground-truth images. As shown in \cref{tab:identity_preservation}, \method\ consistently achieves the second-best results across all three recognition models, surpassed only by OSDFace, which explicitly incorporates an identity loss during training. These results demonstrate the effectiveness of our method in preserving facial identity under severe degradations, even without explicit identity supervision.

\paragraph{\textbf{Downstream Face Recognition.}}To further assess the effectiveness of \method\ in downstream recognition tasks, we evaluate Rank-1 identification accuracy on the real-world SCFace~\cite{grgic2011scface} benchmark at the d3 distance (1.0 m), using a fixed ArcFace recognizer with a ResNet18 backbone. As shown in \cref{tab:scface}, our method achieves the highest average accuracy of 90.5\% across five surveillance cameras, achieving the best or tied-best results on three cameras. These results further demonstrate the ability of \method\ to preserve identity-discriminative facial features under real-world surveillance degradations.

\begin{table}[t]
    \centering
    \caption{Rank-1 face recognition accuracy (\%) across five cameras
    using ArcFace R18. The best and second-best results are highlighted
    in bold and underline, respectively.}
    \label{tab:scface}
    \setlength{\tabcolsep}{4pt}
    \resizebox{\columnwidth}{!}{%
    \begin{tabular}{lcccccc}
        \toprule
        Method & Cam1 & Cam2 & Cam3 & Cam4 & Cam5 & Avg. \\
        \midrule
        GFPGAN     & 92.3 & 88.5 & \underline{90.8} & 91.5 & 78.5 & 88.3 \\
        GPEN       & 94.6 & \underline{90.0} & \textbf{91.5} & 91.5 & \underline{80.0} & \underline{89.5} \\
        VQFR       & 66.9 & 70.8 & 63.1 & 60.0 & 50.0 & 62.2 \\
        CodeFormer & 89.2 & \underline{90.0} & \underline{90.8} & 90.8 & 77.7 & 87.7 \\
        DAEFR      & 65.4 & 66.2 & 62.3 & 58.5 & 58.5 & 62.2 \\
        DifFace    & 79.2 & 79.2 & 78.5 & 86.9 & 72.3 & 79.2 \\
        OSDFace    & 92.3 & \textbf{90.8} & \textbf{91.5} & \textbf{96.2} & 70.0 & 88.2 \\
        VARSR      & \underline{95.4} & 86.9 & 84.6 & 87.7 & 67.7 & 84.5 \\
        \midrule
        \textbf{Ours}
                   & \textbf{96.2} & \textbf{90.8} & \underline{90.8}
                   & \underline{93.9} & \textbf{80.8} & \textbf{90.5} \\
        \bottomrule
    \end{tabular}%
    }
\end{table}

\section{More Visual Comparisons}
\label{sec:more_visual}

\begin{figure*}[t]
    \centering
    \includegraphics[width=\linewidth]{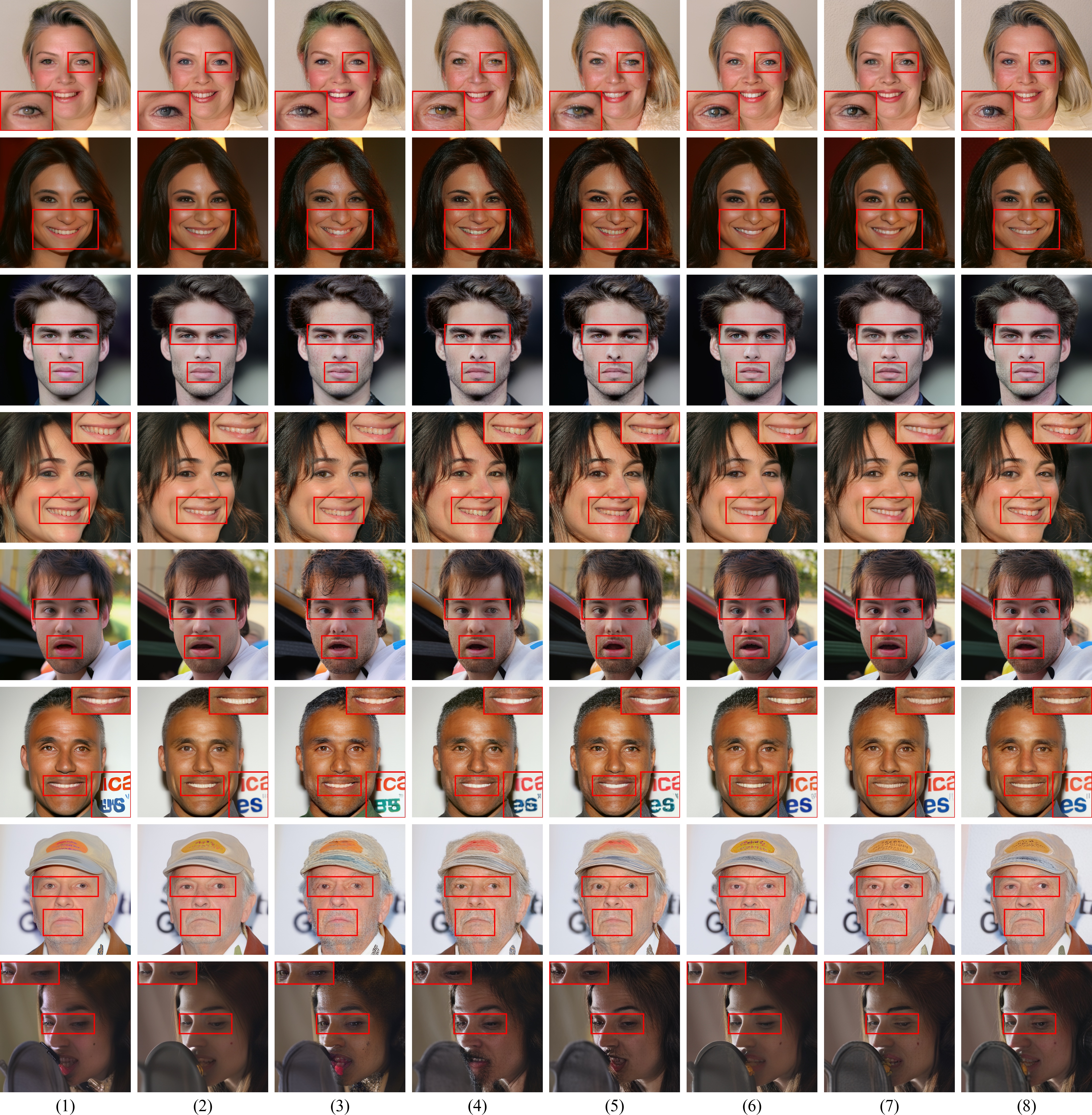}
    \caption{Additional qualitative comparison of ablation settings. (1) VAR only, (2) VAR + Global DINO, (3--5) VAR + MAR with shared learnable token, broadcast global DINO, and spatially aligned local DINO initialization, respectively, (6--8) VAR + Global DINO + MAR with the same three initialization schemes, respectively, where (8) is our full model.}
    \label{fig:supp_ablation_visual}
\end{figure*}

\paragraph{\textbf{Effectiveness of \method{} Design}} 
Here we provide additional visual comparisons of the ablation variants in \figref{fig:supp_ablation_visual}. The baseline VAR roughly reconstructs the global facial layout but exhibits noticeable inconsistencies in local regions, including inaccurate eye shapes, unstable gaze, and over-smoothed textures. Incorporating global DINO guidance improves overall structural semantics, leading to more coherent facial geometry. However, local details in ambiguous regions remain insufficiently constrained. Introducing MAR with shared learnable initialization enhances local texture richness, especially for hair, skin, and facial components, but may introduce hallucinated patterns in challenging regions. Without global DINO guidance in VAR, initializing masked tokens with either broadcast global or spatially aligned local DINO features fails to fully resolve inconsistencies in iris color and tooth arrangement. Incorporating global guidance into VAR improves structural coherence, but subtle inconsistencies in eye appearance persist when MAR uses shared learnable tokens. Replacing these tokens with broadcast global DINO features offers limited improvement, potentially due to spatially irrelevant cues from distant image regions, including the background. In contrast, spatially aligned local DINO initialization complements global semantic guidance by providing position-specific cues for intra-scale refinement. This complementary design reduces local prediction ambiguity and mitigates hallucinated artifacts, yielding more coherent facial structures and natural-looking textures.

\paragraph{\textbf{Comparing with Baseline Methods}}
We provide more qualitative comparisons on both synthetic and real-world datasets, as well as challenging cases with large pose variations and occlusions, to further validate the robustness of \method. Overall, the additional results consistently support the observations in the main paper that our method reduces prediction ambiguity, suppresses hallucinated artifacts, and produces more structurally coherent and semantically faithful restorations.

\begin{figure*}[!t]
    \centering
    \includegraphics[width=0.77\textwidth]{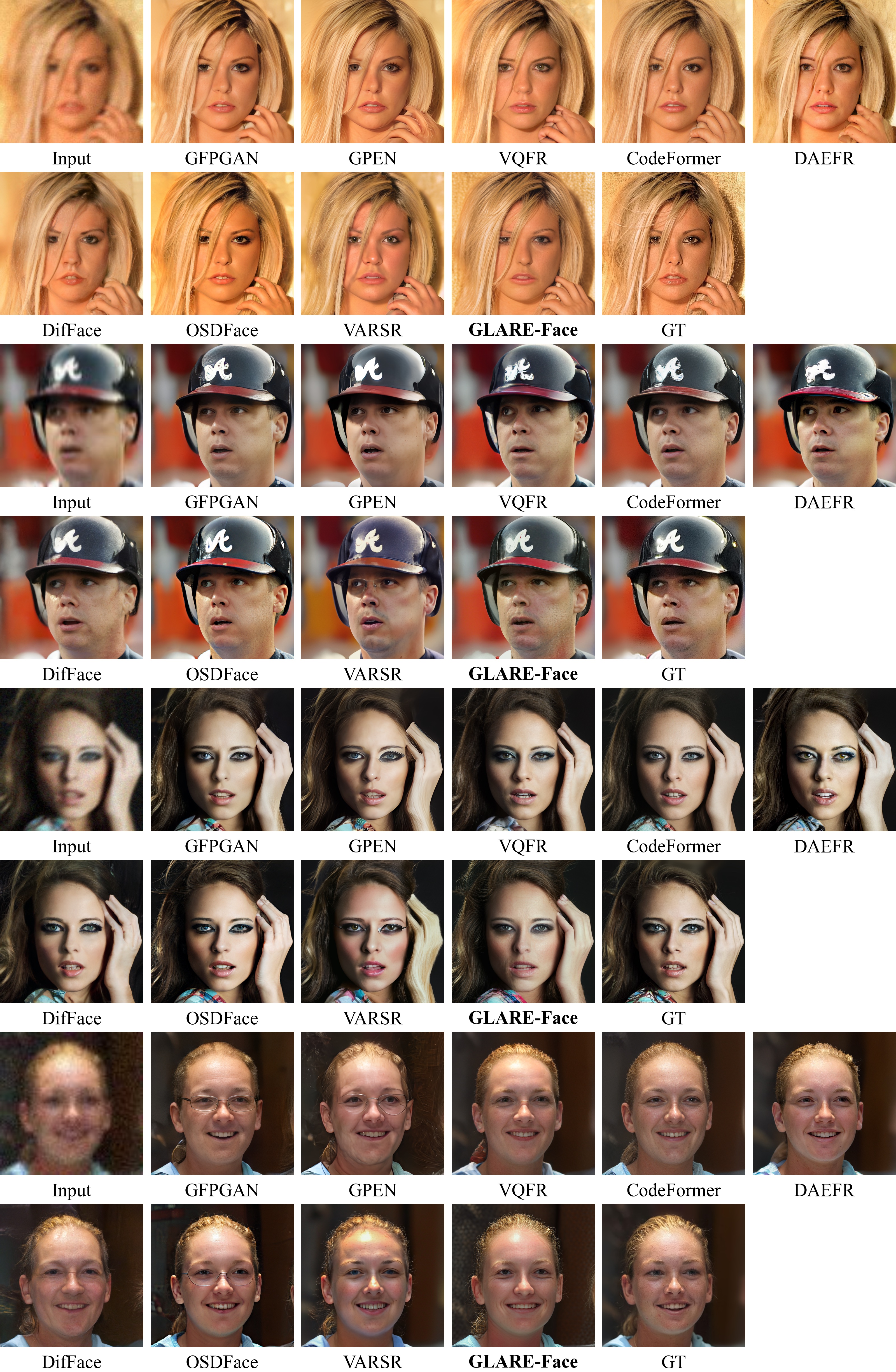}
    \caption{Additional visual comparisons on CelebA-Test with moderate degradation (input FID $\approx 145$). Our method suppresses hallucinated artifacts and better preserves structurally coherent and semantically faithful facial restoration, avoiding unrealistic details such as nonexistent accessories.}
    \label{fig:supp_celeba_145_1}
\end{figure*}

\begin{figure*}[!t]
    \centering
    \includegraphics[width=0.77\textwidth]{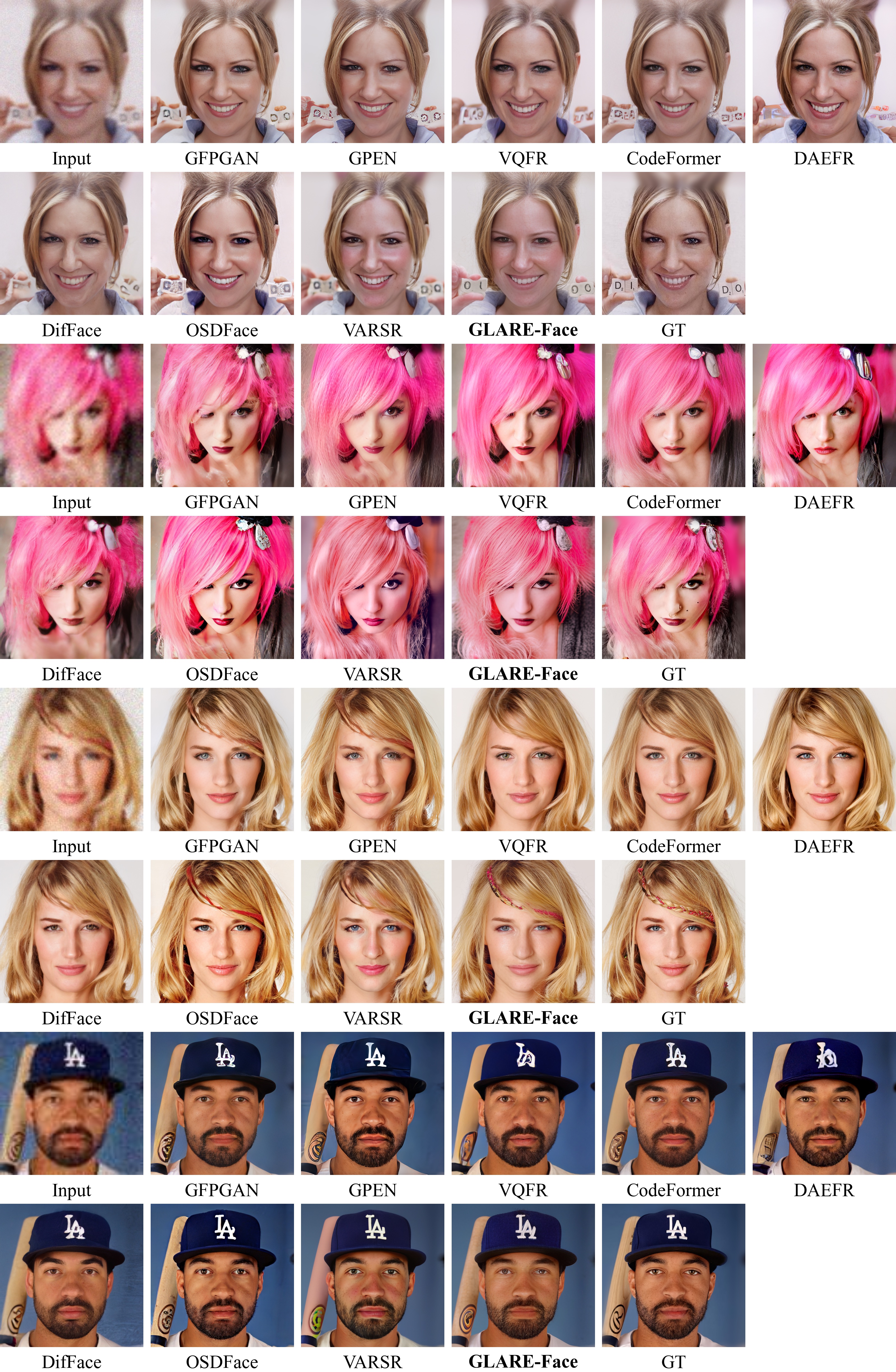}
    \caption{Additional visual comparisons on CelebA-Test with moderate degradation (input FID $\approx 145$). Our method consistently produces more coherent structures and natural textures compared to competing methods}
    \label{fig:supp_celeba_145_2}
\end{figure*}

\begin{figure*}[!t]
    \centering
    \includegraphics[width=0.77\textwidth]{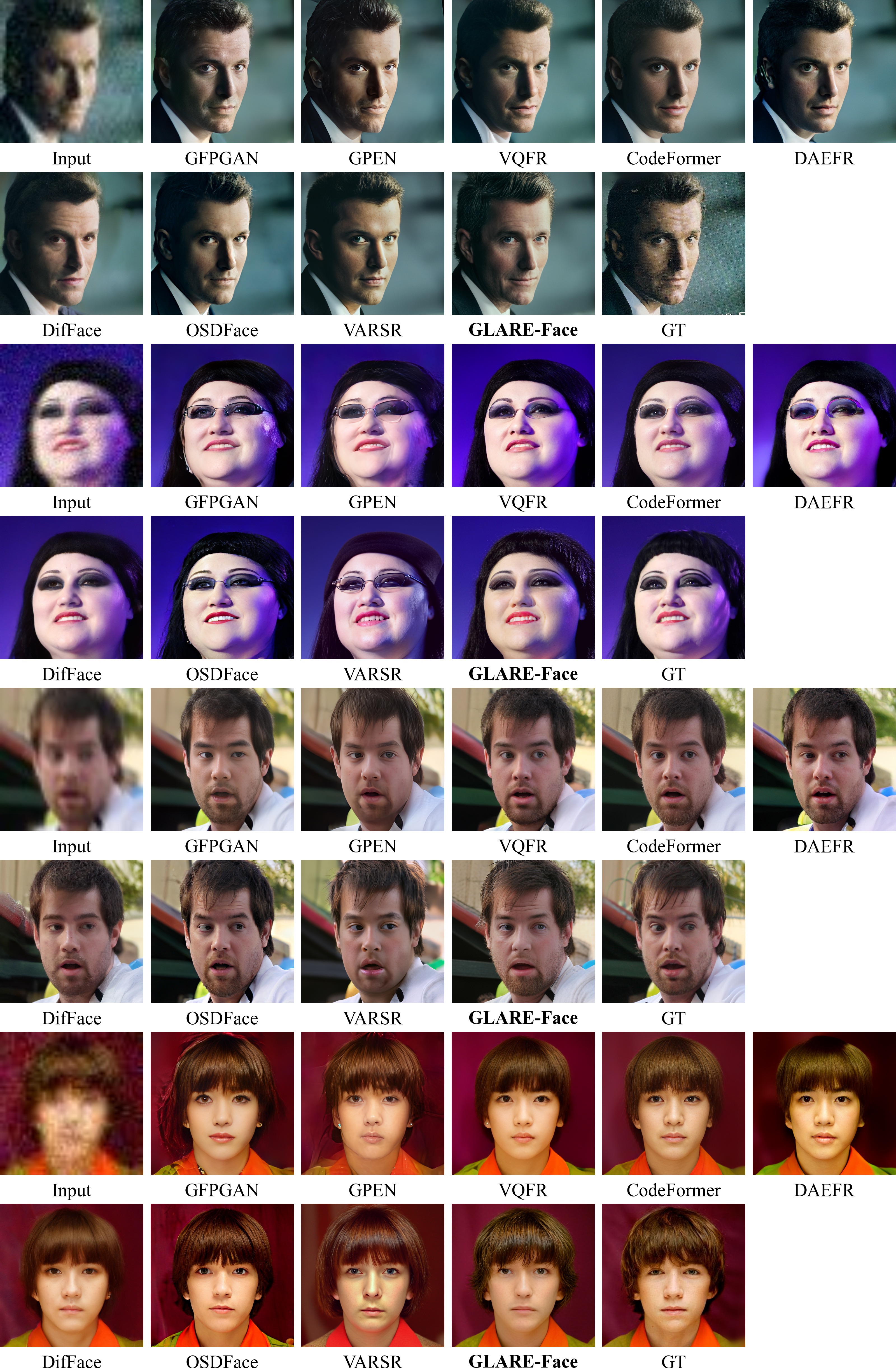}
    \caption{Additional visual comparisons on CelebA-Test under severe degradation (input FID $\approx 199$). Our method effectively suppresses hallucinated artifacts and avoids structural collapse, maintaining semantically consistent facial structures and restore plausible local details.}
    \label{fig:supp_celeba_199_1}
\end{figure*}

\begin{figure*}[!t]
    \centering
    \includegraphics[width=0.77\textwidth]{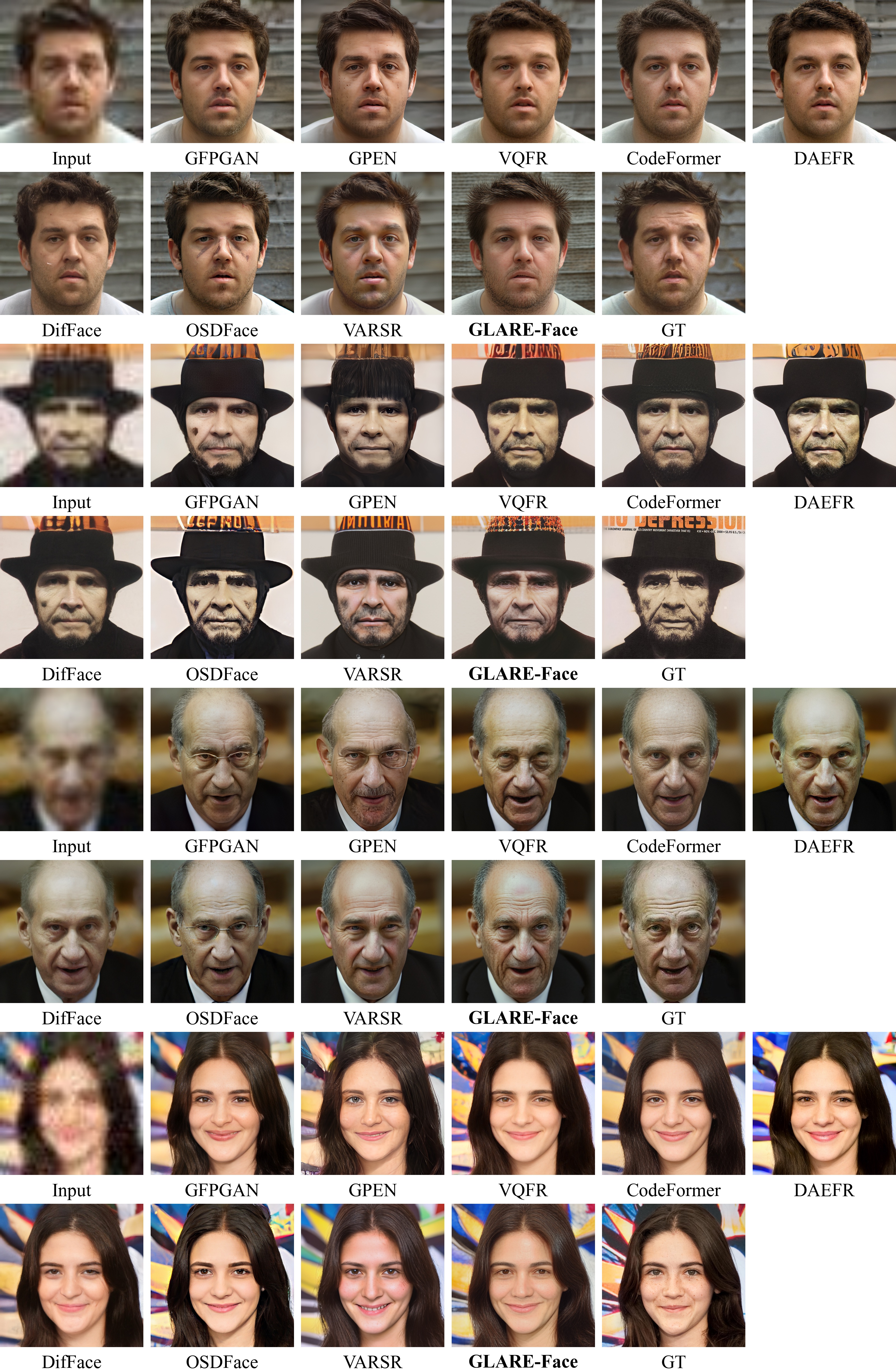}
    \caption{Additional visual comparisons on CelebA-Test under severe degradation (input FID $\approx 199$). Our method effectively suppresses hallucinated artifacts and avoids identity drift, maintaining consistent facial structure and identity under extremely challenging conditions.}
    \label{fig:supp_celeba_199_2}
\end{figure*}

On the synthetic CelebA-Test dataset shown in \figref{fig:supp_celeba_145_1}, \figref{fig:supp_celeba_145_2}, \figref{fig:supp_celeba_199_1} and \figref{fig:supp_celeba_199_2}, we present more examples under relatively challenging degradations, with input FID around 145 and 199. Under the moderate setting, existing methods may already exhibit over-enhancement, hallucinated textures, or semantically inconsistent details, such as unrealistic accessories, distorted local patterns, or unstable facial components. In contrast, our method produces more coherent structures and more faithful local details. Under the more severe degradation setting, these issues become more pronounced, and some methods suffer from obvious structural collapse or identity drift. Benefiting from the global-to-local DINO semantic guidance, \method\ better preserves facial structure and identity consistency while effectively suppressing hallucinated artifacts.

\begin{figure*}[!t]
    \centering
    \includegraphics[width=0.8\textwidth]{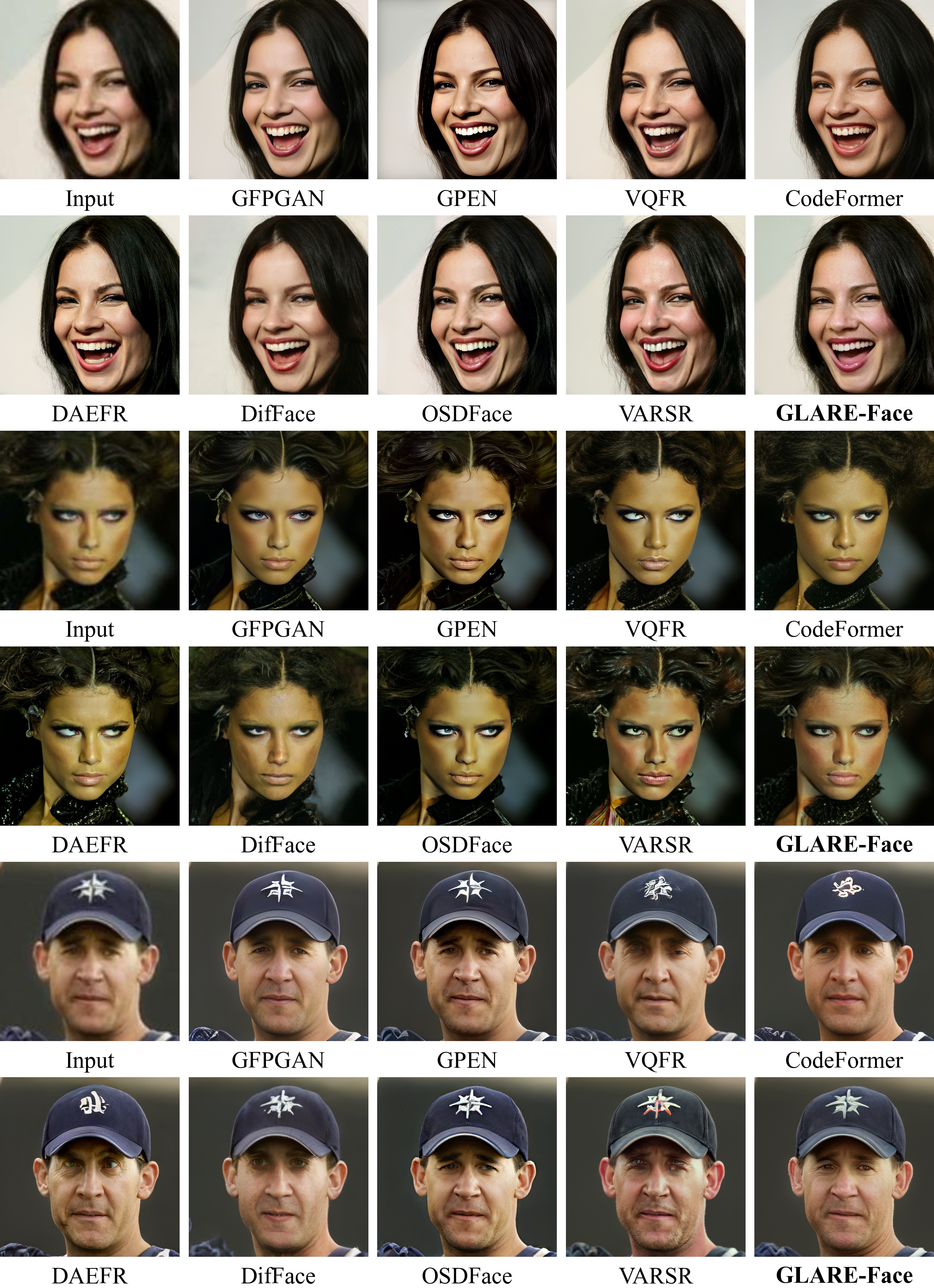}
    \caption{Additional visual comparisons on the real-world LFW-Test dataset. More examples are provided to further demonstrate the effectiveness of our method in preserving facial structure and restoring natural details under real degradations.}
    \label{fig:supp_lfw_more}
\end{figure*}

\begin{figure*}[!t]
    \centering
    \includegraphics[width=0.8\textwidth]{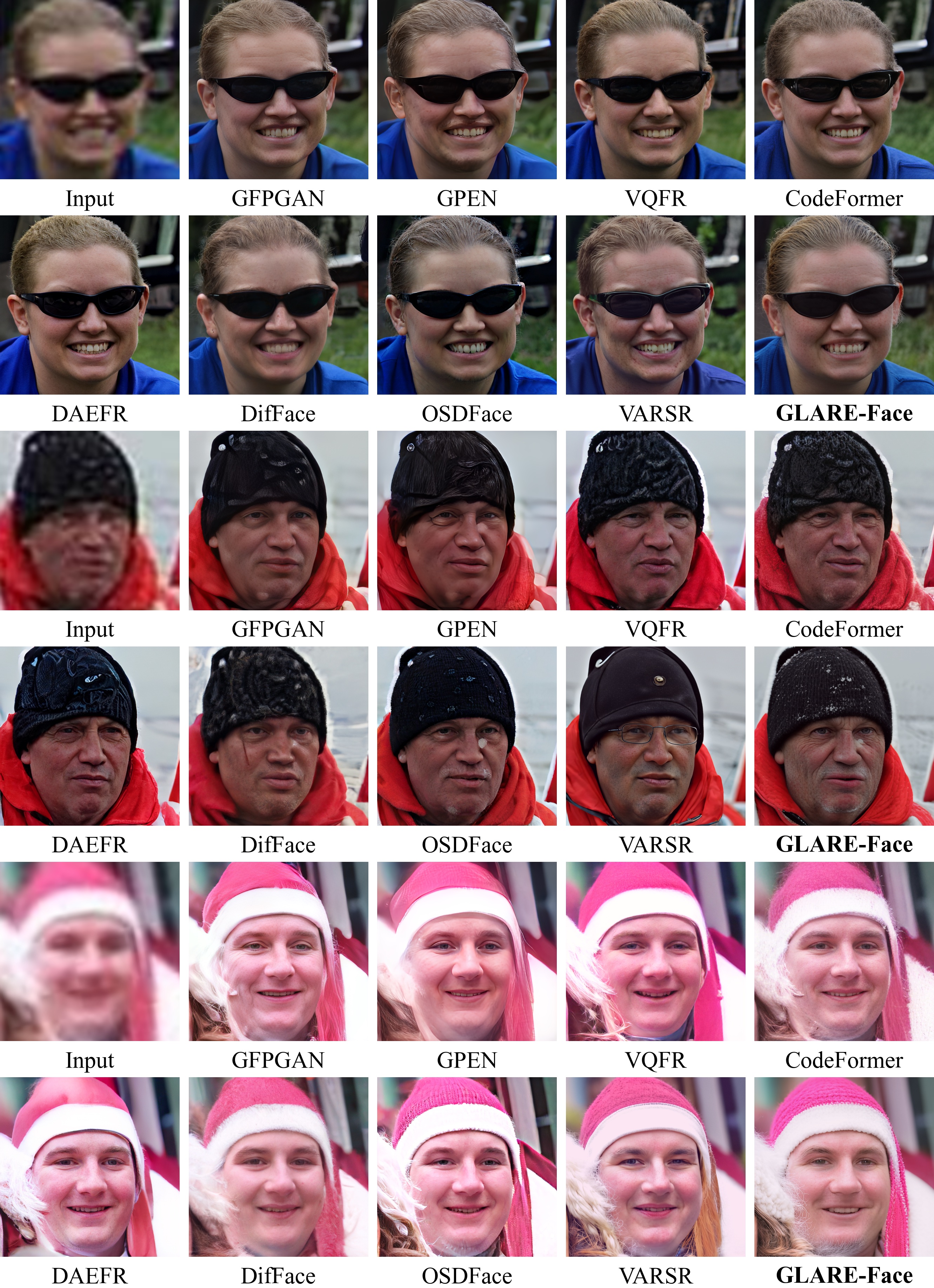}
    \caption{Additional visual comparisons on the real-world WIDER-Test dataset. More challenging examples are presented to further demonstrate the robustness of our method under complex real-world degradations.}
    \label{fig:supp_wider_more}
\end{figure*}

We further provide additional comparisons on the real-world LFW-Test and WIDER-Test datasets in \figref{fig:supp_lfw_more} and \figref{fig:supp_wider_more}, respectively. Compared with synthetic settings, real degradations are more complex and less predictable, making restoration more ambiguous. Nevertheless, our method still maintains clear advantages in structural consistency and semantic fidelity. In particular, it generates more natural facial appearance and avoids unrealistic details that are often observed in competing methods. The results on WIDER-Test further demonstrate the robustness of our framework under more challenging real-world conditions.

\begin{figure*}[!t]
    \centering
    \includegraphics[width=0.8\textwidth]{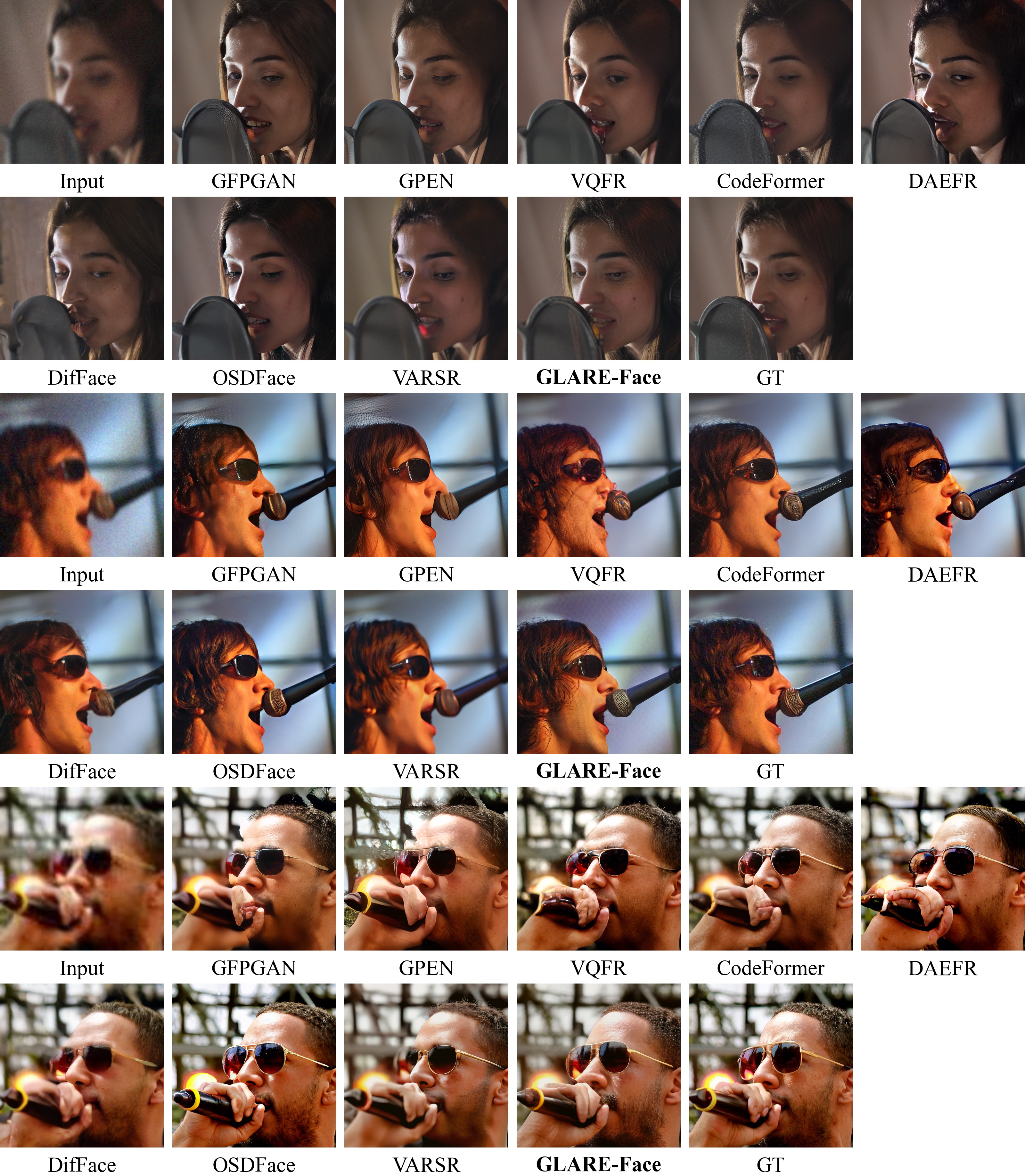}
    \caption{Visual comparisons under challenging cases with large pose variations and occlusions. The results further show that our method can maintain reasonable facial structure and restore faithful local details even in difficult scenarios.}
    \label{fig:supp_pose_occlusion}
\end{figure*}

Finally, we present visual comparisons under difficult cases with large pose variations and occlusions in \figref{fig:supp_pose_occlusion}. These cases are particularly challenging because the visible facial information is incomplete and the restoration process is more prone to semantic drift. As shown in the supplementary results, our method is still able to maintain reasonable facial structure and recover faithful local details, yielding more stable and plausible restorations even in the presence of large pose changes or partial occlusions.

\end{document}